\documentclass[10pt,twocolumn,letterpaper]{article}

\usepackage[pagenumbers]{cvpr} 

\usepackage{stfloats}  

\usepackage{xspace}
\newcommand{\bench}{RoboSimReady\xspace}

\usepackage{graphicx}
\usepackage{booktabs}
\usepackage{multirow}
\usepackage{amssymb}
\usepackage{pifont}
\newcommand{\cmark}{\ding{51}}
\newcommand{\xmark}{\ding{55}}
\newcommand{\pmark}{$\circ$}
\newcommand{\na}{--}
\newcommand{\blank}{--}
\newcommand{\pp}[2]{\begin{tabular}[c]{@{}c@{}}#1\\[-0.35ex]{\color{black!50}#2}\end{tabular}}  

\usepackage{siunitx}
\usepackage{iftex}
\ifXeTeX
  \usepackage{fontspec}
\fi

\usepackage{colortbl}
\definecolor{accscene}{HTML}{1F4E79}\definecolor{accobject}{HTML}{3A6B24}\definecolor{accdemo}{HTML}{7B2C6E}
\definecolor{grprow}{HTML}{F2F2F4}\definecolor{costbar}{HTML}{C9A27E}
\definecolor{mOpus}{HTML}{2A78D6}\definecolor{mSol}{HTML}{EB6834}\definecolor{mDeepSeek}{HTML}{1BAF7A}
\definecolor{mGLM}{HTML}{EDA100}\definecolor{mKimi}{HTML}{E87BA4}\definecolor{mHunyuan}{HTML}{008300}\definecolor{mAstra}{HTML}{7B4FC9}
\newcommand{\mdot}[1]{\textcolor{#1}{\ding{108}}\hspace{0.35em}}
\newcommand{\shade}[3]{\cellcolor{#1!#2}#3}           
\definecolor{scorebar}{HTML}{8C8C96}\newcommand{\scorebar}[2]{\textcolor{scorebar}{\rule{#1pt}{1.1ex}}\,#2}\newcommand{\ci}[2]{\,{\tiny\textcolor{black!55}{[#1,\,#2]}}}  
\newcommand{\grouprow}[2]{\multicolumn{#1}{@{}l}{\textcolor{black!60}{\textsc{#2}}} \\}
\newcommand{\trackhead}[2]{\textcolor{#1}{\textbf{#2}}}

\usepackage{listings}
\lstdefinestyle{prompt}{basicstyle=\ttfamily\scriptsize, breaklines=true, breakatwhitespace=true, columns=fullflexible,
  keepspaces=true, frame=single, rulecolor=\color[gray]{0.75}, backgroundcolor=\color[gray]{0.97}, xleftmargin=2pt,
  xrightmargin=2pt, framesep=4pt, aboveskip=6pt, belowskip=6pt, showstringspaces=false, literate={–}{{--}}1 {—}{{---}}1 {’}{{'}}1 {≥}{{$\geq$}}1 {≤}{{$\leq$}}1 {×}{{$\times$}}1 {→}{{$\rightarrow$}}1}

\usepackage{fontawesome5}
\usepackage{tikz}
\newcommand{\rsrlogo}{\raisebox{-0.22em}{\begin{tikzpicture}[x=1em,y=1em,line join=round,scale=0.62]
  \fill[cvprblue!25] (0,1)--(0.866,0.5)--(0,0)--(-0.866,0.5)--cycle;
  \fill[cvprblue!70] (-0.866,0.5)--(0,0)--(0,-1)--(-0.866,-0.5)--cycle;
  \fill[cvprblue]    (0.866,0.5)--(0,0)--(0,-1)--(0.866,-0.5)--cycle;
  \draw[white,line width=0.04em] (-0.866,0.5)--(0,0)--(0.866,0.5) (0,0)--(0,-1);
\end{tikzpicture}}}
\definecolor{illinoisorange}{HTML}{FF5F05}\definecolor{illinoisblue}{HTML}{13294B}

\newcommand{\rsrlink}[3]{{\color{cvprblue}#1}\,\href{#2}{#3}}

\definecolor{cvprblue}{rgb}{0.21,0.49,0.74}
\usepackage[breaklinks,colorlinks,allcolors=cvprblue]{hyperref}

\def\confName{CVPR}
\def\confYear{2027}

\title{\rsrlogo\ RoboSimReady: Can Coding Agents Construct Simulation\\ from Real Observation for Robot Interaction?}

\author{
  \textbf{Bingxuan Li}\quad \textbf{Siqi Song}\quad \textbf{Rui Yang}\quad \textbf{Jiarui Yao}\quad \textbf{Yizhuo Wu}\\
  \textbf{Hanyang Chen}\quad \textbf{Chenyu Wan}\quad \textbf{Ziwen Chen}\quad \textbf{Mingru Zhu}\quad \textbf{Chinar Deshpande}\\
  \textbf{Nan Huang}\quad \textbf{Yifan Shen}\quad \textbf{Huan Zhang}\quad \textbf{Tong Zhang}\\[3pt]
  \ University of Illinois Urbana-Champaign\\[6pt]
  {\rsrlink{\faGlobe}{https://robosimready.github.io}{https://robosimready.github.io}}
}
\hypersetup{pdftitle={RoboSimReady: Can Coding Agents Construct Simulation from Real Observation for Robot Interaction?},
  pdfauthor={Bingxuan Li, Siqi Song, Rui Yang, Jiarui Yao, Yizhuo Wu, Hanyang Chen, Chenyu Wan, Ziwen Chen, Mingru Zhu, Chinar Deshpande, Nan Huang, Yifan Shen, Huan Zhang, Tong Zhang}}

\begin{document}
\raggedbottom
\twocolumn[{%
\renewcommand\twocolumn[1][]{#1}%
\maketitle
\begin{center}
  \centering
  \includegraphics[width=\linewidth]{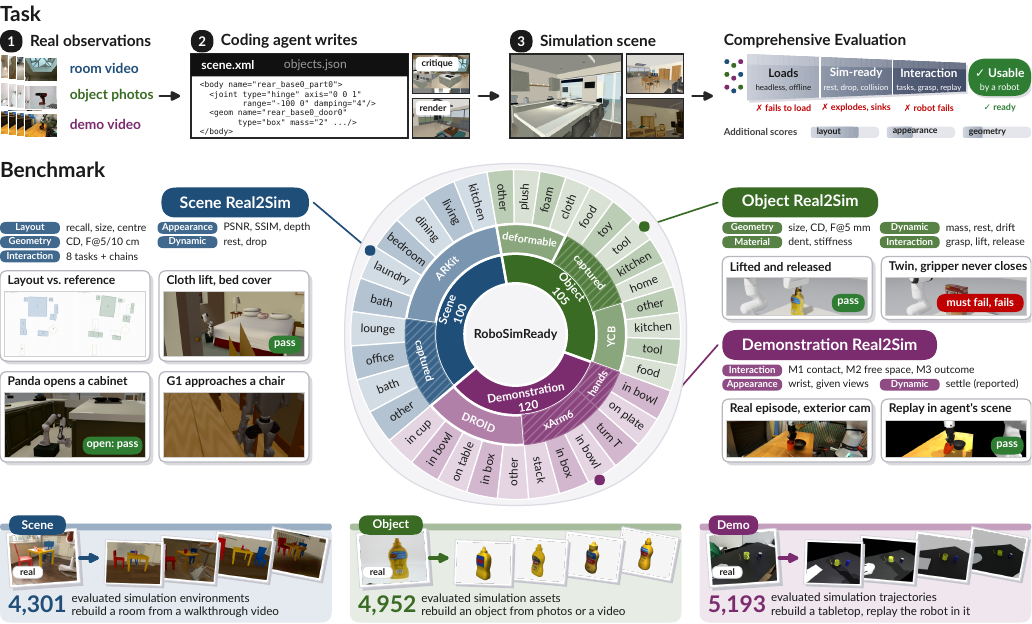}
 \captionof{figure}{\textbf{Overview of RoboSimReady.} From a room video, object references, or the recorded robot demonstration, a coding agent builds the matching simulation. RoboSimReady evaluates these simulations with comprehensive metrics on simulation readiness, from appearance and geometry to physics and robot interaction, to answer one question: \textit{Can coding agents build worlds in which robots can reliably act?}}
  \label{fig:teaser} 
  \vspace{0.6em}
\end{center}%
}]
\begin{abstract}
Simulation is a proving ground for robot learning and evaluation, yet building high-fidelity simulated worlds still demands costly manual effort. Despite rapid gains in coding agents, it remains unclear whether they can turn real observations into physically valid environments where robots can reliably act. To address this gap, we introduce \textbf{RoboSimReady}, a benchmark for Simulation-Ready Real2Sim, spanning three tracks in two simulation engines: Scene Real2Sim, Object Real2Sim and Demonstration Real2Sim. 
Given a room video, object references or a robot demonstration, an agent builds native simulator assets, which we evaluate for loading, stability under contact and robot interaction. We develop a reusable test protocol that turns simulation readiness into explicit, executable requirements and identifies defects that prevent robot use. It combines deterministic physical checks with robot tests of articulation, grasping and demonstration replay, while measuring reconstruction fidelity separately. Known-good assets and deliberately broken counterparts test whether the evaluator accepts functioning simulations and detects specific defects. Across six coding agents evaluated on all items, the highest composite score is 43 out of 100. Our analysis shows that agents fail at different readiness checks, from loading and physics failures to inconsistent object manifests, and that robots can rarely operate the rooms agents build. By making readiness requirements explicit and identifying where assets fail, RoboSimReady provides a testbed for developing coding agents that construct simulations robots can use.
\end{abstract}
\section{Introduction}
\label{sec:intro}

Simulation is an important part of robot learning: policies are trained, stress-tested and compared inside simulated worlds~\cite{li2024simpler,nasiriany2024robocasa,li2023behavior1k}, and the fidelity of these worlds bounds what the policies can learn. However, scaling simulation is hard. Every simulated world still begins as assets built by hand, and turning one real kitchen, bottle or lab bench into a faithful digital twin takes an expert days: measuring geometry, choosing collision proxies, assigning masses and frictions, authoring joints with limits and handles, and debugging penetrations until the scene holds still. Coding agents~\cite{jimenez2024swebench,chan2025mlebench} offer a way to scale this work: from real observations, they can write thousands of lines of MJCF or USD, render the result, compare it with the input and iterate. Yet a scene can look right and still be useless. An agent may rebuild a kitchen whose renders closely resemble the real room, while the cabinet doors are rigid boxes without hinges, the kettle sinks a few millimetres into the counter and no robot base fits beside the island. The scene looks right, but a robot can do nothing in it.

Existing work covers parts of this problem. Real-to-sim systems reconstruct interactive scenes and objects and use them for downstream robot learning~\cite{dai2024acdc,torne2024rialto,chen2024urdformer,mandi2025real2code,li2026motormind,le2025articulateanything}, and recent benchmarks evaluate agent-generated scenes and simulations~\cite{hu2024scenecraft,gu2025blendergym,tang2026video2world,ying2026scintbench}. What is missing is a shared, audited protocol for testing whether agent-built assets are usable by robots across rooms, objects and recorded demonstrations. Such a protocol needs native assets in two engines, separate tests of physical readiness and robot interaction, and validation against known failures.

To address the gap, we introduce \bench, a benchmark and reusable test protocol for \emph{Simulation-Ready Real2Sim}: given real observations, an agent builds a simulation asset that loads, starts at rest, survives contact and supports robot interaction (\cref{sec:task}). \bench covers the assets a robot meets in three tracks (\cref{fig:teaser}): \emph{Scene Real2Sim} rebuilds rooms from a walkthrough video, \emph{Object Real2Sim} rigid and deformable objects from photos or a video, and \emph{Demonstration Real2Sim} the tabletop of a recorded robot episode, whose motion is then replayed in the agent's scene. Every track runs in MuJoCo~\cite{todorov2012mujoco} and Isaac Sim~\cite{isaacsim}, on public data and on a private split of our own captures that is never released and serves as a generalization check with its own distribution. In total, \bench holds 100 rooms, 105 objects and 120 robot episodes. 

\begin{figure*}[t]
  \centering
  \includegraphics[width=\linewidth]{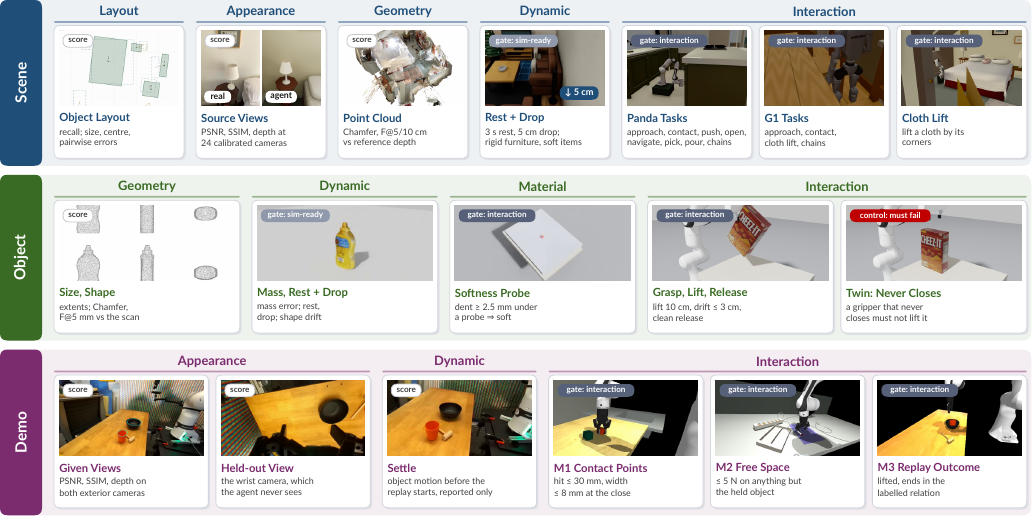}
  \caption{\textbf{Evaluation protocol of \bench.} Each row represents a track and each card a metric, grouped into six categories. \emph{Gate} cards are pass/fail verdicts that decide whether a submission is simulation-ready and whether robots succeed in it. \emph{Score} cards are reported on a 0--100 scale, or as raw values where marked reported, and do not determine pass/fail verdicts. \emph{Control} cards show the expected failure. }
  \label{fig:metrics}
  \vspace{-0.1in}
\end{figure*}

To evaluate these reconstructions, the protocol checks loading, stability and contact, as well as whether each object's manifest is consistent. A manifest identifies the simulated parts belonging to an object. Assets that pass the readiness checks proceed to robot tests. The evaluation covers six metric categories (\cref{fig:metrics}), with reconstruction fidelity measured separately. Robot tests cover room tasks and multi-step chains for two robots, object grasping, and contact, free-space and outcome measures for replay; deformable tests measure softness. Known-good assets and broken twins test whether the evaluator accepts functioning simulations and detects specific defects.

We evaluate six coding agents in identical sandboxes. Each item receives three independent sessions of 15, 30 and 45 minutes, with time, tokens and cost recorded. The task is far from solved: the highest composite score is 43 of 100 in a 45-minute session. Our detailed analysis shows that each tier fails at a different gate: weaker agents produce files that do not load, mid-tier agents fail physical tests, and the strongest agents produce inconsistent object manifests.

In summary, the main contributions of our work are:
\begin{enumerate}
  \item \textbf{Task and benchmark.} We formulate Simulation-Ready Real2Sim and build \bench across three tracks and two engines, with a private split of our own captures.
  \item \textbf{A reusable readiness protocol.} We define executable tests for physical readiness and robot interaction, with reconstruction fidelity measured separately. Rules are fixed in advance and tested on known-good assets and broken twins.
  \item \textbf{A diagnosis of where coding agents fail.} Across more than 14,000 sessions of six coding agents, we trace failures to loading, physics and object manifests, and find that robots reach targets in rooms that load but rarely operate them.
\end{enumerate}

\section{Related Work}
\label{sec:related}

\Cref{tab:related} compares \bench with prior and contemporaneous work.

\noindent\textbf{Real-to-Sim Reconstruction.}
Real-to-sim pipelines reconstruct specific types of assets. URDFormer~\cite{chen2024urdformer}, Real2Code~\cite{mandi2025real2code} and Articulate-Anything~\cite{le2025articulateanything} infer articulated objects from images. Digital cousins~\cite{dai2024acdc} retrieve assets that resemble a captured scene. DRAWER~\cite{xia2025drawer} turns a scene video into an interactive twin, PolaRiS~\cite{jain2026polaris} rebuilds evaluation scenes from video scans, and RialTo~\cite{torne2024rialto} builds digital twins for policy fine-tuning. Agentic Real2Sim~\cite{chen2026agenticreal2sim} uses a tailored vision-language pipeline with perception tools to turn DROID recordings into MuJoCo twins for policy rollouts, judged by a vision-language model. These systems develop reconstruction methods for particular settings. We fix the observations and evaluation procedure while allowing coding agents to choose their tools and method.

WorldMirror~\cite{xu2026worldmirror} uses specialist agents and generative 3D tools to rebuild DROID tabletops in Isaac Sim and replay the recorded trajectories. Video2World~\cite{tang2026video2world} benchmarks coding agents that rebuild tabletop interactions from videos and act in them with their own controls. ScIntBench~\cite{ying2026scintbench} tests the interaction readiness of rooms generated from text. SceneAgent~\cite{hollis2026sceneagent} scores programs that regenerate a capture's dynamics, while Agentic RSR~\cite{li2026agenticrsr} reconstructs a workspace for real-to-sim-to-real training. In \bench, agents receive the same real observations and sandbox, and the evaluator supplies the robots and recorded motions. \\

\noindent\textbf{Benchmarks for Coding Agents.} Coding agents are increasingly helpful for diverse tasks~\cite{ning2026code, li-etal-2025-metal}.  SWE-bench~\cite{jimenez2024swebench} and MLE-bench~\cite{chan2025mlebench} evaluate coding agents with executable tests. SceneCraft~\cite{hu2024scenecraft} and BlenderGym~\cite{gu2025blendergym} evaluate graphics code by image or geometry similarity. We extend this executable, agent-agnostic design to physical readiness and robot interaction. \\

\noindent\textbf{Evaluating Simulation Environments.}
Simulation environments are evaluated using passive stability, penetration statistics, downstream policy success or vision-language assessments of rendered videos~\cite{bansal2024videophy,meng2024phygenbench}. We evaluate robot interaction with scripted controllers under fixed rules and validate the evaluator on sound scenes and broken twins (\cref{sec:controls}).

\begin{table}[t]
  \centering
  \footnotesize
  \setlength{\tabcolsep}{2.6pt}
  \resizebox{\linewidth}{!}{\begin{tabular}{@{}lccccccccc@{}}
    \toprule
     & Real & \multicolumn{3}{c}{Asset} & Code & & \multicolumn{3}{c}{Evaluation} \\
    \cmidrule(lr){3-5}\cmidrule(l){8-10}
    Method & input & Scene & Object & Demo & agent & Engines & Physics & Robot & Valid. \\
    \midrule
    URDFormer~\cite{chen2024urdformer} & \cmark & \pmark & \cmark & \xmark & \xmark & 1 & \xmark & \pmark & \xmark \\
    Real2Code~\cite{mandi2025real2code} & \cmark & \xmark & \cmark & \xmark & \pmark & 1 & \xmark & \pmark & \xmark \\
    Articulate-Anything~\cite{le2025articulateanything} & \cmark & \xmark & \cmark & \xmark & \pmark & 1 & \pmark & \pmark & \xmark \\
    ACDC~\cite{dai2024acdc} & \cmark & \cmark & \xmark & \xmark & \xmark & 1 & \cmark & \cmark & \xmark \\
    RialTo~\cite{torne2024rialto} & \cmark & \cmark & \xmark & \xmark & \xmark & 1 & \cmark & \cmark & \xmark \\
    Agentic Real2Sim~\cite{chen2026agenticreal2sim} & \cmark & \xmark & \cmark & \cmark & \pmark & 1 & \cmark & \cmark & \xmark \\
    \midrule
    SceneCraft~\cite{hu2024scenecraft} & \xmark & \cmark & \xmark & \xmark & \cmark & \na & \xmark & \xmark & \xmark \\
    BlenderGym~\cite{gu2025blendergym} & \xmark & \pmark & \pmark & \xmark & \cmark & \na & \xmark & \xmark & \xmark \\
    \midrule
    WorldMirror$^\ddagger$~\cite{xu2026worldmirror} & \cmark & \xmark & \cmark & \cmark & \pmark & 1 & \cmark & \cmark & \xmark \\
    Video2World$^\ddagger$~\cite{tang2026video2world} & \cmark & \xmark & \cmark & \cmark & \cmark & $\geq$2 & \cmark & \cmark & \pmark \\
    ScIntBench$^\ddagger$~\cite{ying2026scintbench} & \xmark & \cmark & \xmark & \xmark & \pmark & 1 & \cmark & \cmark & \pmark \\
    \midrule
    \bench (ours) & \cmark & \cmark & \cmark & \cmark & \cmark & 2 & \cmark & \cmark & \cmark \\
    \bottomrule
  \end{tabular}}
\caption{\textbf{Comparison with related work.} Scene, Object and Demo denote reconstructed asset types; Code agent denotes general-purpose coding agents; Engines counts supported simulators. Physics and Robot denote physical and robot-interaction evaluation; Valid. denotes evaluator validation. \cmark: yes, \pmark: partially, \xmark: no, $^\ddagger$: contemporaneous.}
\label{tab:related}
\end{table}
\section{Task Formalization}
\label{sec:task}

\subsection{Evaluation Tracks}
\label{sec:taskdef}
Given an observation $\mathcal{O}$ and a target engine $e \in \{\text{MuJoCo}, \text{Isaac Sim}\}$, an agent $\pi$ produces a simulation asset $\mathcal{S} = \pi(\mathcal{O}, e)$ within a wall-clock budget $B$. The agent does not receive fidelity scores. The three tracks differ in $\mathcal{O}$ and in the contents of $\mathcal{S}$:
\begin{itemize}
  \item \textbf{Scene Real2Sim}: $\mathcal{O}{=}(V, a)$ is a room walkthrough video $V$ and the dimensions $a$ of one reference object, marked in a frame. $\mathcal{S}$ is a full interactive room with every visible object.
  \item \textbf{Object Real2Sim}: for a rigid object, $\mathcal{O}{=}(I_{1:3}, n)$ contains three photos $I_{1:3}$ and a name and category $n$, without size or mass; for a deformable, $\mathcal{O}{=}(I, V, t)$ contains an image $I$, a manipulation video $V$ and a material note $t$. $\mathcal{S}$ is a rigid body, or a surface or volume deformable.
  \item \textbf{Demonstration Real2Sim}: $\mathcal{O}{=}(V_{1,2}, K, T, \tau, \ell)$ is two exterior videos of a real robot demonstration with intrinsics $K$, extrinsics $T$ in the robot frame, frame times $\tau$ and the instruction $\ell$. The wrist camera, joints, gripper and object poses are withheld. $\mathcal{S}$ is a tabletop with named \texttt{moved}, \texttt{target} and \texttt{table} bodies.
\end{itemize}

\subsection{Agent Sandbox}
\label{sec:sandbox}
Each session runs in its own Docker container with all capabilities dropped (MuJoCo: 4 CPUs, \SI{12}{GB}; Isaac Sim: one GPU, 12 CPUs, \SI{48}{GB}). The agent uses its own CLI, shell, file and web-search tools, along with Blender. Network access is limited to a proxy for the model provider and web search, with downloads blocked. Agents may not search for the benchmark item, and its media are stripped of metadata and names. An output specification for each track and engine gives the readiness rules and output files; the room specification also asks for at least three rounds of rendering, critique and refinement. Prompts state the public self-check rules but omit fidelity metrics and held-out views. Each budget $B \in \{15, 30, 45\}$ minutes is evaluated in a separate session, which ends at the deadline and is scored in its final state.

\subsection{Simulation-Ready Assets}
\label{sec:asset}
Every track asks for a simulation asset $\mathcal{S} = (\mathcal{G}, \mathcal{P}, \mathcal{J}, \mathcal{M})$, where $\mathcal{G}$ is the visual and collision geometry, $\mathcal{P}$ the physical parameters (mass, friction, material), $\mathcal{J}$ the articulation (joints with limits, and handle points on moving parts), and $\mathcal{M}$ a manifest that maps every object to its bodies, a free-text label and its interaction points (handle, grasp, spout, cloth corners). A body is a simulated physical component; a cabinet may have separate frame and door bodies. The evaluator uses the manifest to identify each object's bodies and interaction points before testing it. An asset is \emph{simulation-ready} if it is:
\begin{itemize}
  \item \textbf{Loadable}: it loads in the target engine without a graphical interface or network access, with no forbidden elements.
  \item \textbf{At rest}: during a \SI{3}{s} passive rollout, no contact penetrates deeper than \SI{5}{mm} for more than \SI{20}{ms}, the state stays finite, and no body exceeds \SI{5}{m/s}.
  \item \textbf{Drop-stable}: every free object, raised by \SI{5}{cm} and released, obeys the same limits.
  \item \textbf{Physically plausible}: touchable surfaces have collision, free bodies have plausible mass, furniture is rigid, and soft items are native deformables (MuJoCo flex, Isaac Sim surface or volume deformables).
  \item \textbf{Consistent manifest}: every manifest entry resolves to its own bodies, with unique identifiers and labels.
\end{itemize}
These criteria define physical readiness under the protocol. Fidelity and successful interaction are evaluated separately: a stable asset may still have the wrong geometry, a jammed joint or an unusable collider (\cref{sec:protocol}).
\section{Data and Evaluation Protocol}
\label{sec:bench}

\bench follows four design principles. First, \emph{simulation-ready before photorealistic}: appearance is measured but does not excuse a broken simulation. Second, \emph{real inputs and private references}: agents receive observations, while scans, annotations and the evaluator stay outside the sandbox. Third, \emph{two engines with one protocol}: observations and evaluation principles are shared, with engine-specific asset requirements and rankings. Fourth, verdicts are \emph{numeric, frozen and validated}: each item's protocol is fixed from its ground truth and verified by a person, every rule is tested on broken twins, and no vision-language model decides a verdict.

\subsection{Data}
\label{sec:data}
Each track pairs public groups from existing datasets, which provide breadth and reference-grade ground truth, with our own private captures, which have not been released (\cref{fig:teaser}, details in the supplementary material).

\noindent\textbf{Scenes.} We use 86 ARKitScenes~\cite{baruch2021arkitscenes} rooms, sampled evenly over six room types, with 3D boxes, a LiDAR mesh and 24 calibrated RGB-D source cameras as references. Our private captures add 14 rooms less common in home datasets (offices, meeting rooms and others), each with a manually annotated layout, aligned cameras and a reference point cloud.

\noindent\textbf{Objects.} We use 30 YCB objects~\cite{calli2015ycb} with scans and published masses, and 55 private everyday objects with measured sizes, including 20 with a validated reference shape. Material evaluation uses 20 deformables from GAUGE~\cite{wang2026gauge} and Deform360~\cite{li2026deform360}: six fabrics and fourteen volumetric solids, with size and mass withheld.

\noindent\textbf{Demonstrations.} We use 88 DROID~\cite{khazatsky2024droid} Franka Panda episodes from 7 labs, selected using automatic filters and a calibration check. The private groups add new embodiments: an xArm6 repeating six tasks four times (24 episodes) and two YAM arms with five-fingered Sharpa Wave hands (8 episodes). Every episode has a hand-reviewed end-state relation (\eg \emph{orange cup} \textsc{in} \emph{black bowl}).

\subsection{Evaluation Protocol}
\label{sec:protocol}
The evaluator reads submitted scene files without executing agent code and aligns them to the reference without rescaling, so scale errors remain part of the reconstruction error. It scores six metric categories.

\noindent\textbf{Layout.} Recall of annotated objects, their size, centre and pairwise-distance errors, and whether furniture is rigid and soft items are native deformables.

\noindent\textbf{Appearance.} PSNR, SSIM~\cite{wang2004ssim} and depth error at the source cameras of rooms and at the given and held-out wrist views of demonstrations.

\noindent\textbf{Geometry.} Chamfer distance between reconstructed and reference point clouds, and F-score at distance thresholds of 5 and \SI{10}{cm} for rooms and \SI{5}{mm} for objects. Private objects are scored on size, and on shape where a reference exists.

\noindent\textbf{Dynamic.} The readiness rules of \cref{sec:asset}, the mass error of public rigid objects, the rest drift of deformables, and how far a demonstration's object moves before the replay starts.

\noindent\textbf{Material (softness).} A deformable is judged soft if a spring-loaded probe pressed \SI{5}{mm} into it leaves a dent of at least \SI{2.5}{mm}.

\noindent\textbf{Interaction.} We evaluate whether agent-generated simulations support physically grounded robot interactions across three settings: room-scale manipulation and navigation, object-level grasping, and demonstration replay. 

\noindent\emph{Rooms.} For each room, we evaluate a mobile Franka Panda and a Unitree G1 on a fixed task catalog $\mathcal{C}$ derived from the room's annotations. The catalog covers approach, surface contact, push, open, pick, pour, cloth lift, navigation, and multi-step chains; navigation follows an A* base path computed over the collision geometry. In Isaac Sim, we run all task types except pick, pour, and cloth lift. The evaluator positions each robot's base kinematically (an \emph{assisted mount}), while the simulator computes scene contacts without artificially attaching objects to the gripper. We compute the pass rate over the \emph{full} catalog as $\mathrm{Pass}(\mathcal{S}) = \frac{1}{|\mathcal{C}|}\sum_{c \in \mathcal{C}} \mathbf{1}[c \text{ succeeds in } \mathcal{S}]$. A task receives zero credit if a required target, joint, or handle is missing, or if the controller cannot execute it (\emph{inconclusive}). Rooms that fail any readiness gate receive an interaction score of zero. 

\noindent\emph{Objects.} A Panda grasps the object, lifts it by \SI{10}{cm}, and releases it. A pass requires a two-sided hold, minimal in-hand drift, and a clean release. 

\noindent\emph{Demonstrations.} We replay the recorded robot's log open loop in the agent-generated tabletop scene. A replay passes if \textbf{M1} the gripper contacts the object where the real gripper did, \textbf{M2} no other robot link pushes against the scene, and \textbf{M3} the object ends in the labelled relation.

\subsection{Evaluator Validation}
\label{sec:controls}
To test whether the evaluator accepts functioning simulations and detects specific defects, we build \emph{sound} assets and \emph{broken twins} for every track and engine. The defects include a table without collision, a doorway blocked by an invisible wall, a drawer without a joint, a box offered as a bottle, a frictionless or \SI{50}{kg} object, a table moved by \SI{5}{cm}, a welded object, scripted motion, and more (see the supplementary material). Under the protocol, the room controls (Panda 25/25 and G1 7/7 in MuJoCo, 19/19 and 5/5 in Isaac Sim), the 9 interaction controls, the point-cloud controls and the 16 public replay controls per engine behave as expected. The rigid-object controls give 10/10 in MuJoCo and 12/13 in Isaac Sim, where an over-stiff block at half size passes the physics test but fails its grasp.

\section{Evaluation Results}
\label{sec:exp}

\begin{table*}[t]
  \centering
  \footnotesize
  \setlength{\tabcolsep}{3pt}
  \resizebox{\linewidth}{!}{
\begin{tabular}{@{}lccccc@{\hspace{8pt}}cccc@{\hspace{8pt}}cc@{\hspace{8pt}}cccc@{\hspace{8pt}}c@{}}
    \toprule
     & \multicolumn{5}{c}{\trackhead{accscene}{Scene}} & \multicolumn{4}{c}{\trackhead{accobject}{Object}} & \multicolumn{2}{c}{\trackhead{accdemo}{Demonstration}} & \multicolumn{4}{c}{\textbf{Cost per session}} & \textbf{Overall} \\
    \cmidrule(lr){2-6}\cmidrule(lr){7-10}\cmidrule(lr){11-12}\cmidrule(lr){13-16}\cmidrule(l){17-17}
    Agent & Layout & Appear. & Geom. & Dyn. & Inter. & Geom. & Dyn. & Mat. & Inter. & Appear. & Inter. & Time & In & Out & \$ & Score \\
    \midrule
    \grouprow{17}{MuJoCo}
    \mdot{mOpus}Claude Opus 5.5 & \shade{accscene}{30}{\underline{67.1}} & \shade{accscene}{16}{\textbf{35.3}} & \shade{accscene}{13}{\underline{28.1}} & \shade{accscene}{42}{\underline{94.0}} & \shade{accscene}{6}{\textbf{13.3}} & \shade{accobject}{30}{\textbf{66.4}} & \shade{accobject}{41}{\textbf{91.4}} & \shade{accobject}{22}{\textbf{50.0}} & \shade{accobject}{29}{\textbf{65.4}} & \shade{accdemo}{20}{\underline{43.9}} & \shade{accdemo}{6}{\textbf{12.5}} & 7.6 & 1.7 & 29.3 & 1.09 & \scorebar{10.4}{\textbf{43.4}}\ci{40.5}{46.5} \\
    \mdot{mSol}GPT-6.1 Sol & \shade{accscene}{33}{\textbf{73.0}} & \shade{accscene}{14}{\underline{32.2}} & \shade{accscene}{14}{\textbf{32.1}} & \shade{accscene}{45}{\textbf{100.0}} & \shade{accscene}{6}{\underline{12.5}} & \shade{accobject}{26}{57.2} & \shade{accobject}{39}{\underline{86.7}} & \shade{accobject}{20}{\underline{45.0}} & \shade{accobject}{23}{51.9} & \shade{accdemo}{20}{\textbf{45.5}} & \shade{accdemo}{5}{\underline{11.7}} & 25.1 & 6.9 & 44.2 & 0.93 & \scorebar{9.8}{\underline{40.6}}\ci{37.9}{43.4} \\
    \mdot{mDeepSeek}DeepSeek V4.1 Flash & \shade{accscene}{28}{61.6} & \shade{accscene}{12}{27.1} & \shade{accscene}{10}{21.5} & \shade{accscene}{17}{37.0} & \shade{accscene}{3}{6.1} & \shade{accobject}{27}{\underline{60.9}} & \shade{accobject}{37}{81.9} & \shade{accobject}{4}{10.0} & \shade{accobject}{27}{\underline{59.6}} & \shade{accdemo}{17}{38.3} & \shade{accdemo}{3}{7.5} & 30.4 & 8.3 & 94.0 & 0.10 & \scorebar{8.0}{33.2}\ci{30.5}{36.0} \\
    \mdot{mGLM}GLM 5.3 Flash & \shade{accscene}{16}{34.9} & \shade{accscene}{8}{17.0} & \shade{accscene}{5}{12.0} & \shade{accscene}{4}{9.0} & \shade{accscene}{1}{2.6} & \shade{accobject}{22}{48.8} & \shade{accobject}{35}{77.1} & \shade{accobject}{11}{25.0} & \shade{accobject}{21}{46.2} & \shade{accdemo}{5}{11.1} & \shade{accdemo}{2}{4.2} & 38.7 & 7.2 & 80.5 & 0.28 & \scorebar{5.3}{22.1}\ci{18.9}{25.0} \\
    \mdot{mKimi}Kimi K3.1 Pro & \shade{accscene}{28}{62.9} & \shade{accscene}{11}{24.7} & \shade{accscene}{10}{22.0} & \shade{accscene}{12}{27.0} & \shade{accscene}{3}{6.9} & \shade{accobject}{27}{59.6} & \shade{accobject}{38}{84.8} & \shade{accobject}{20}{\underline{45.0}} & \shade{accobject}{25}{55.8} & \shade{accdemo}{17}{38.0} & \shade{accdemo}{5}{10.8} & 35.5 & 5.7 & 46.1 & 1.77 & \scorebar{8.3}{34.8}\ci{31.8}{38.0} \\
    \mdot{mHunyuan}Hunyuan 4 & \shade{accscene}{7}{14.5} & \shade{accscene}{3}{7.2} & \shade{accscene}{2}{4.4} & \shade{accscene}{2}{5.0} & \shade{accscene}{0}{0.9} & \shade{accobject}{14}{30.7} & \shade{accobject}{22}{48.6} & \shade{accobject}{14}{30.0} & \shade{accobject}{13}{28.8} & \shade{accdemo}{0}{0.6} & \shade{accdemo}{0}{0.0} & 44.9 & 1.8 & 42.4 & 0.26 & \scorebar{3.0}{12.4}\ci{9.6}{15.6} \\
    \grouprow{17}{Isaac Sim}
    \mdot{mOpus}Claude Opus 5.5 & \shade{accscene}{33}{\underline{74.0}} & \shade{accscene}{17}{\textbf{38.1}} & \shade{accscene}{13}{\textbf{28.4}} & \shade{accscene}{42}{\textbf{93.0}} & \shade{accscene}{13}{\textbf{29.2}} & \shade{accobject}{30}{\textbf{66.9}} & \shade{accobject}{42}{\textbf{93.3}} & \shade{accobject}{29}{\textbf{65.0}} & \shade{accobject}{16}{34.6} & \shade{accdemo}{22}{\underline{49.8}} & \shade{accdemo}{3}{6.7} & 18.5 & 1.9 & 31.0 & 0.95 & \scorebar{10.1}{\textbf{42.3}}\ci{39.5}{44.9} \\
    \mdot{mSol}GPT-6.1 Sol & \shade{accscene}{33}{72.4} & \shade{accscene}{14}{\underline{30.2}} & \shade{accscene}{12}{\underline{26.1}} & \shade{accscene}{40}{\underline{89.0}} & \shade{accscene}{10}{\underline{22.8}} & \shade{accobject}{25}{\underline{56.4}} & \shade{accobject}{38}{\underline{83.8}} & \shade{accobject}{4}{10.0} & \shade{accobject}{18}{\textbf{40.4}} & \shade{accdemo}{24}{\textbf{52.6}} & \shade{accdemo}{4}{\textbf{10.0}} & 30.5 & 12.7 & 47.1 & 1.02 & \scorebar{9.2}{\underline{38.4}}\ci{35.8}{41.2} \\
    \mdot{mDeepSeek}DeepSeek V4.1 Flash & \shade{accscene}{34}{\textbf{74.8}} & \shade{accscene}{13}{29.2} & \shade{accscene}{11}{24.7} & \shade{accscene}{28}{63.0} & \shade{accscene}{9}{19.1} & \shade{accobject}{25}{55.3} & \shade{accobject}{37}{82.9} & \shade{accobject}{14}{\underline{30.0}} & \shade{accobject}{16}{\underline{36.5}} & \shade{accdemo}{18}{40.5} & \shade{accdemo}{1}{1.7} & 36.2 & 7.3 & 83.1 & 0.09 & \scorebar{8.1}{33.6}\ci{30.6}{36.8} \\
    \mdot{mGLM}GLM 5.3 Flash & \shade{accscene}{22}{48.9} & \shade{accscene}{4}{8.1} & \shade{accscene}{7}{14.8} & \shade{accscene}{4}{9.0} & \shade{accscene}{1}{2.4} & \shade{accobject}{18}{40.4} & \shade{accobject}{28}{61.9} & \shade{accobject}{7}{15.0} & \shade{accobject}{13}{28.8} & \shade{accdemo}{4}{9.3} & \shade{accdemo}{0}{0.0} & 41.7 & 5.8 & 62.3 & 0.21 & \scorebar{4.0}{16.6}\ci{13.9}{19.5} \\
    \mdot{mKimi}Kimi K3.1 Pro & \shade{accscene}{29}{63.8} & \shade{accscene}{10}{23.1} & \shade{accscene}{9}{20.7} & \shade{accscene}{8}{18.0} & \shade{accscene}{3}{5.8} & \shade{accobject}{23}{50.3} & \shade{accobject}{34}{76.2} & \shade{accobject}{7}{15.0} & \shade{accobject}{11}{25.0} & \shade{accdemo}{19}{42.5} & \shade{accdemo}{4}{\underline{9.2}} & 41.2 & 6.6 & 39.6 & 1.96 & \scorebar{6.4}{26.8}\ci{24.1}{29.7} \\
    \mdot{mHunyuan}Hunyuan 4 & \shade{accscene}{7}{15.7} & \shade{accscene}{4}{7.9} & \shade{accscene}{2}{4.8} & \shade{accscene}{4}{8.0} & \shade{accscene}{1}{1.8} & \shade{accobject}{13}{28.0} & \shade{accobject}{17}{37.1} & \shade{accobject}{0}{0.0} & \shade{accobject}{5}{11.5} & \shade{accdemo}{0}{0.5} & \shade{accdemo}{0}{0.0} & 44.6 & 2.1 & 48.1 & 0.30 & \scorebar{1.8}{7.4}\ci{5.6}{9.6} \\
    \bottomrule
\end{tabular}
 }
  \caption{\textbf{Main results} (45-minute session, 0--100 scale, public and private items, categories defined in \cref{sec:exp}). Overall is the mean of the three track scores, with its 95\% bootstrap interval over items in brackets. Cost per session: wall minutes, input tokens (M), output tokens (k) and US dollars at list price. \textbf{Bold}: best, \underline{underlined}: second best. Shading grows with the value.}
  \label{tab:main}
\end{table*}

\subsection{Evaluation Setup}
\noindent\textbf{Agents.} We evaluate six models with default CLI settings: Claude Opus~5.5 (Claude Code), GPT-6.1 Sol (Codex CLI), and DeepSeek V4.1 Flash, GLM 5.3 Flash, Kimi K3.1 Pro and Hunyuan 4, all four through CodeBuddy. Results therefore describe each model together with its CLI. GPT-6 Astra ran on the private split only (\cref{tab:private_small}).

\noindent\textbf{Metrics.} Each item is evaluated in three independent sessions with budgets of 15, 30 and 45 minutes. Tables report the 45-minute session and its cost, and \cref{tab:budget} gives the other budgets. Category scores average bounded metrics on a 0--100 scale; unbounded errors are reported in the supplementary material. For rooms, Layout is recall and correct body type, Appearance is SSIM, Geometry is F-score at 5 and 10\,cm, Dynamic measures physical validity, and Interaction is the room task pass rate. For objects, Geometry is F-score at 5\,mm, Dynamic measures physical validity and simulation readiness, Material measures softness, and Interaction is the grasp pass rate. For demonstrations, Appearance is the SSIM of four views, and Interaction is the replay pass rate, with the M1, M2 and M3 pass rates as diagnostics. A submission that fails to load scores zero in every category, so missing outputs receive no credit. Each track score gives Interaction half the weight and divides the remaining weight equally among the other categories, and Overall is the mean of the three track scores. Analyses pool the public sessions of all three budgets unless stated otherwise.

\subsection{Main Results}
\begin{figure*}[t]
  \centering
  \includegraphics[width=\linewidth]{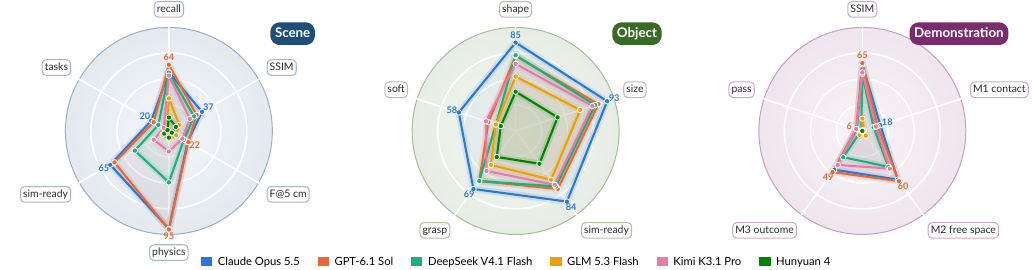}
  \caption{\textbf{Agent profiles.} One public metric per axis (0--100, 45-minute session, mean of the two engines), with a session that does not load scoring zero. Size accuracy is 100 minus the relative size error. The number on each axis is the best agent's value.}
  \vspace{-0.1in}
  \label{fig:res_agents}
\end{figure*}

\label{sec:main}

\Cref{tab:main} reports category scores, cost and overall score per agent and engine. Claude Opus~5.5 scores highest, with 43 of 100 in MuJoCo (95\% CI 40--47) and 42 in Isaac Sim (40--45). GPT-6.1 Sol follows 3 to 4 points behind, with overlapping confidence intervals. Every other agent trails the leader by at least 5 points.

\noindent\textbf{Agent profiles.} \Cref{fig:res_agents} compares agent profiles across public metrics. GPT-6.1 Sol and Claude Opus~5.5 recall 64\% and 57\% of a room's objects, against 13\% for Hunyuan 4, while the fraction of physically valid rooms ranges from 6\% (Hunyuan 4) to 95\% (GPT-6.1 Sol). Claude Opus~5.5 grasps 69\% of graspable YCB objects (the 21 that fit the gripper), compared with 60\% for GPT-6.1 Sol and DeepSeek V4.1 Flash and 31\% for Hunyuan 4. Replay contact success ranges from 2\% for GLM 5.3 Flash to 18\% for the best agent. 

\noindent\textbf{Differences across tracks.} Using the track scores that make up Overall, Claude Opus~5.5 reaches 67 on objects but 35 on rooms and 28 on demonstrations in MuJoCo (55, 44 and 28 in Isaac Sim). Object grasping scores reach 65, while room interaction scores reach at most 13 in MuJoCo and 29 in Isaac Sim, and replay scores at most 13. The lead also changes with the track. GPT-6.1 Sol edges out Claude Opus~5.5 on demonstrations in both engines (29 vs.\ 28 and 31 vs.\ 28), and DeepSeek V4.1 Flash grasps second best in MuJoCo (60 vs.\ 65) but its room score is 21 versus 35 for Claude Opus~5.5. Rooms and replays separate agents most: Hunyuan 4 scores 4 on rooms and 0 on demonstrations in MuJoCo, compared with 33 on objects.

\subsection{Time and Cost Analysis}
\label{sec:agents}

\begin{table}[b]
  \centering\footnotesize\setlength{\tabcolsep}{2.5pt}
  \resizebox{\linewidth}{!}{
\begin{tabular}{@{}lcccc@{\hspace{6pt}}cccc@{}}
    \toprule
     & \multicolumn{4}{c}{MuJoCo} & \multicolumn{4}{c}{Isaac Sim} \\
    \cmidrule(lr){2-5}\cmidrule(l){6-9}
    Agent & 15\,min & 30\,min & 45\,min & Best & 15\,min & 30\,min & 45\,min & Best \\
    \midrule
    \mdot{mOpus}Claude Opus 5.5 & \textbf{43.7} & \textbf{43.3} & \textbf{43.4} & \textbf{52.0} & \textbf{38.4} & \textbf{40.7} & \textbf{42.3} & \textbf{49.3} \\
    \mdot{mSol}GPT-6.1 Sol & \underline{39.5} & \underline{41.8} & \underline{40.6} & \underline{47.0} & \underline{36.0} & \underline{39.1} & \underline{38.4} & \underline{45.6} \\
    \mdot{mDeepSeek}DeepSeek V4.1 Flash & 23.9 & 32.5 & 33.2 & 39.0 & 10.6 & 30.0 & 33.6 & 38.9 \\
    \mdot{mGLM}GLM 5.3 Flash & 15.0 & 16.7 & 22.1 & 27.6 & 5.0 & 12.1 & 16.6 & 19.5 \\
    \mdot{mKimi}Kimi K3.1 Pro & 22.3 & 32.6 & 34.8 & 38.3 & 6.8 & 21.2 & 26.8 & 26.8 \\
    \mdot{mHunyuan}Hunyuan 4 & 0.5 & 3.0 & 12.4 & 12.4 & 0.0 & 1.5 & 7.4 & 7.4 \\
    \bottomrule
\end{tabular}
 }
  \caption{\textbf{Overall score by time budget}: the session at each budget and the best of three.}
  \label{tab:budget}
\end{table}

\noindent\textbf{More time helps the weaker agents most.} From 15 to 45 minutes, DeepSeek V4.1 Flash rises from 24 to 33 in MuJoCo and from 11 to 34 in Isaac Sim, while Claude Opus~5.5 already reaches 44 and 38 at 15 minutes (\cref{tab:budget}). Taking the best of the three sessions per item would add up to 9 points over the 45-minute session, and Claude Opus~5.5 and GPT-6.1 Sol lead at every budget. 

\noindent\textbf{Score per dollar and per minute.} DeepSeek V4.1 Flash achieves the highest score per dollar (352 points, compared with 42 for Claude Opus~5.5). Claude Opus~5.5 achieves the highest score per minute (4.0, compared with at most 1.4 for the other agents). The median cost of a 45-minute session ranges from \$0.09 to \$1.81. GPT-6 Astra, run on the private split only because of its cost, scores 47 in MuJoCo and 43 in Isaac Sim, ranking second and third, respectively, at four to seven times Claude Opus~5.5's cost per session (\cref{tab:private_small}).

\begingroup\clubpenalty=10000\setlength{\parskip}{4pt}\section{Discussion}
\label{sec:discussion}

\noindent\textbf{Asset formats affect cross-engine comparisons.} 
Claude Opus~5.5 and GPT-6.1 Sol lead in both engines, and most category scores are similar across the two engines. Agent outputs differ across formats: 111 of 516 room--agent pairs are simulation-ready only in Isaac Sim, largely because the manifest errors common in MJCF (\cref{sec:robot}) do not arise in USD. Object grasp success is 11 to 31 points lower in Isaac Sim (\cref{tab:main}).

\noindent\textbf{Corrected outputs pass the full protocol.}
For 30 items per track, a human expert manually repaired the agents' outputs using the same observations as the agents and without access to the evaluator's ground truth within 45 min. Every repaired asset passed all readiness gates and robot tasks, showing that these requirements can be met from the given observations on the evaluated items.

\begin{figure}[b]
  \centering
  \includegraphics[width=\linewidth]{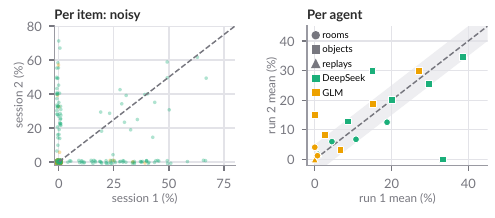}
  \caption{\textbf{Run-to-run variation.} \emph{Left}: room task pass of two sessions per room. \emph{Right}: agent means of two runs (band $\pm$5), with deformable softness and private Isaac Sim rooms outside it.}
  \label{fig:run_to_run}
\end{figure}

\noindent\textbf{Performance on private captures.} 
Most agents score at least as high on our unreleased private captures as on public items (\cref{tab:private_small}), using the same metric categories. The splits differ in content, so this comparison does not isolate training-data familiarity. Claude Opus~5.5 scores 48 on private versus 45 on public items in MuJoCo. The exceptions are Claude Opus~5.5 in Isaac Sim (43 vs.\ 47) and Hunyuan~4 in MuJoCo (9 vs.\ 16). For object grasping, 11 of 12 agent--engine pairs perform better on public YCB objects than on private ones. Our audit of agent web-search logs found no queries for reference specifications.

\begin{table}[t]
  \centering\footnotesize\setlength{\tabcolsep}{3pt}
  \resizebox{0.8\linewidth}{!}{
\begin{tabular}{@{}lcc@{\hspace{8pt}}cc@{}}
    \toprule
     & \multicolumn{2}{c}{MuJoCo} & \multicolumn{2}{c}{Isaac Sim} \\
    \cmidrule(lr){2-3}\cmidrule(l){4-5}
    Agent & Overall & \$/session & Overall & \$/session \\
    \midrule
    \mdot{mOpus}Claude Opus 5.5 & \textbf{47.8} & 0.81 & \underline{43.3} & 0.88 \\
    \mdot{mSol}GPT-6.1 Sol & 45.7 & 0.96 & \textbf{44.4} & 1.30 \\
    \mdot{mDeepSeek}DeepSeek V4.1 Flash & 42.2 & 0.09 & 37.3 & 0.08 \\
    \mdot{mGLM}GLM 5.3 Flash & 35.1 & 0.26 & 20.2 & 0.20 \\
    \mdot{mKimi}Kimi K3.1 Pro & 42.8 & 1.55 & 32.4 & 1.81 \\
    \mdot{mHunyuan}Hunyuan 4 & 9.4 & 0.27 & 10.1 & 0.36 \\
    \mdot{mAstra}GPT-6 Astra & \underline{46.8} & 3.32 & 42.8 & 6.07 \\
    \bottomrule
\end{tabular}
 }
  \caption{\textbf{Private items only}: overall score (without the Material category) and cost per session. GPT-6 Astra ran on the private split only. Full results in the supplementary material.}
  \vspace{-0.3in}
  \label{tab:private_small}
\end{table}

\begin{samepage}
\noindent\textbf{Aggregate scores are more stable than individual outcomes.} We ran DeepSeek V4.1 Flash and GLM 5.3 Flash on 2,092 combinations of item, budget and engine twice (\cref{fig:run_to_run}). Per item, room task pass rates differ by 7 points on average and one in four grasp or softness verdicts changes. Per agent, means move by at most 1.5 points on public MuJoCo rooms and replays and 4 on YCB grasps and public Isaac Sim rooms, but by up to 33 on deformable softness (20 to 60 sessions) and 16 on private Isaac Sim rooms (18 sessions). Most public aggregate scores change by fewer than 5 points, while Material and private room scores vary more.\par
\end{samepage}

\subsection{Where do agents fail?}
\label{sec:robot}

\begin{figure*}[t]
  \centering
  \includegraphics[width=\linewidth]{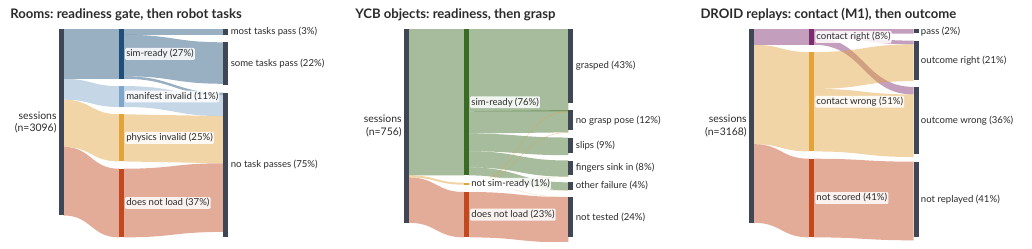}
  \caption{\textbf{Where agents fail.} All public sessions of all agents in both engines flow from the readiness gate or, for replays, the contact check (middle) to the robot outcome (right). Band thickness is the share of sessions. Rooms: share of the task catalog passed, counted only in simulation-ready rooms (most: $\geq$50\%). Objects: graspable YCB objects. Replays: contact check (M1), then outcome (M3).}
  \label{fig:disc_failures}
\end{figure*}

\begin{figure*}[t]
  \centering
  \includegraphics[width=\linewidth]{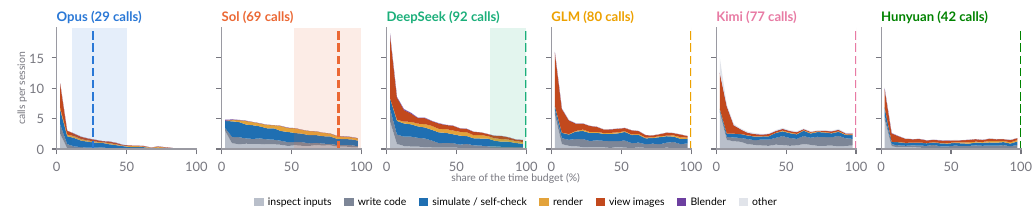}
  \caption{\textbf{Agent trajectories.} Tool calls per session over the time budget, by activity (60 sampled public sessions per agent and track). Dashed line and band: median and interquartile stop time.}
  \label{fig:disc_trajectories}
  \vspace{0pt}
\end{figure*}

\noindent\textbf{Failures cascade from the file to the robot.} Failures occur at successive evaluation stages in every track (\cref{fig:disc_failures}). Only 27\% of room sessions pass the readiness checks, and only 12\% of those pass most robot tasks. On graspable YCB objects, 76\% of sessions are simulation-ready, but only 56\% of those pass grasping, lifting and release. For DROID, 41\% of sessions are never replayed and 2\% pass. Readiness is therefore the first bottleneck for rooms.

\noindent\textbf{Each tier stops at a different gate.} Weaker agents fail before physics runs: 90--92\% of Hunyuan 4's and 58--66\% of GLM 5.3 Flash's rooms do not load. Mid-tier agents load but break physics (44\% of DeepSeek V4.1 Flash's MuJoCo rooms). The strongest agents produce inconsistent manifests: 56\% of their MuJoCo room sessions break a manifest rule, yet 83\% of their Isaac Sim rooms are simulation-ready.

\noindent\textbf{Robots reach targets but rarely operate the rooms.} Across public rooms that load, robots reach their targets in 67--71\% of attempts. Opening remains difficult: only 89 of 3,213 opening attempts across both engines succeed. In 71\% of failed pulls after a grip, the joint moves less than 2\% of its range, indicating a jammed joint. On shared task types, the leading agents succeed at similar rates across engines (see the supplementary material); Isaac Sim's higher room Interaction score reflects more rooms passing the readiness checks.

\begin{samepage}
\noindent\textbf{Grasping depends on more than visual accuracy.} Grasps fail on simulation-ready objects when no grasp pose is available, the object slips, or the fingers sink into collision geometry thinner than the visible surface. Grasp success stays between 27 and 62\% across bins of size, mass and shape error with no consistent trend. Grasping also depends on collision geometry and contact parameters that visual shape metrics do not fully capture.\par
\end{samepage} 

\noindent For deformable objects, only Claude Opus~5.5 makes most submissions soft (55--58\% over all sessions, \cref{tab:main}). 

\noindent\textbf{Right result, wrong grasp.} Of the 735 scored DROID replays that end in the labelled relation, only 133 (18\%) grasp where the real gripper did (\cref{fig:disc_failures}). An outcome-only judge would credit the rest, so contact at the recorded grasp location is part of the verdict.

\subsection{How do agents work?}
\label{sec:behaviour}

\noindent\textbf{When agents stop.} Sessions that stop early more often produce valid files (\cref{fig:disc_trajectories}). This association may reflect differences in item difficulty or model capability. Claude Opus~5.5 makes half its tool calls in the first tenth of the budget, stops at a median 29\%, and almost all its rooms load. GLM 5.3 Flash, Kimi K3.1 Pro and Hunyuan 4 call tools until the deadline, and only 9--58\% of their rooms load. DeepSeek V4.1 Flash's rooms load in 94\% of the sessions it ends itself and in 71\% of those stopped at the deadline. GPT-6.1 Sol continues working late into the budget but writes a loadable scene by 7\% of its budget. 

\noindent\textbf{Working styles differ.} Claude Opus~5.5 makes about 29 calls per session and DeepSeek V4.1 Flash makes 92. GPT-6.1 Sol devotes the largest share of calls to simulation (46\%) and Kimi K3.1 Pro the smallest (17\%). The Codex CLI logs no image views, so GPT-6.1 Sol's image use is unknown.

\section{Limitations and Conclusion}
\label{sec:conclusion}
\noindent\textbf{Limitations and Future Work.} The evaluation uses scripted planners, assisted mounts, open-loop replay and a sandbox that blocks downloads. Future work can link readiness to policy training and real-world transfer, add feedback for contacts sensitive to small errors and incorporate external 3D foundation models.

\medskip \noindent\textbf{Conclusion.} \bench provides a testbed and reusable protocol for developing coding agents that construct simulations robots can use. The highest composite score is 43 of 100 in a 45-minute session, and each agent tier fails at a different readiness gate. Robots can reach targets but rarely operate the rooms agents build. We will release the public data, evaluator, controls and session logs.
\par\endgroup
\clearpage 

{
    \small
    \bibliographystyle{ieeenat_fullname}
    \bibliography{main}

\begin{thebibliography}{33}
\providecommand{\natexlab}[1]{#1}
\providecommand{\url}[1]{\texttt{#1}}
\expandafter\ifx\csname urlstyle\endcsname\relax
  \providecommand{\doi}[1]{doi: #1}\else
  \providecommand{\doi}{doi: \begingroup \urlstyle{rm}\Url}\fi

\bibitem[Bansal et~al.(2025)Bansal, Lin, Xie, Zong, Yarom, Bitton, Jiang, Sun, Chang, and Grover]{bansal2024videophy}
Hritik Bansal, Zongyu Lin, Tianyi Xie, Zeshun Zong, Michal Yarom, Yonatan Bitton, Chenfanfu Jiang, Yizhou Sun, Kai-Wei Chang, and Aditya Grover.
\newblock {VideoPhy}: Evaluating physical commonsense for video generation.
\newblock In \emph{International Conference on Learning Representations (ICLR)}, 2025.

\bibitem[Baruch et~al.(2021)Baruch, Chen, Dehghan, Dimry, Feigin, Fu, Gebauer, Joffe, Kurz, Schwartz, and Shulman]{baruch2021arkitscenes}
Gilad Baruch, Zhuoyuan Chen, Afshin Dehghan, Tal Dimry, Yuri Feigin, Peter Fu, Thomas Gebauer, Brandon Joffe, Daniel Kurz, Arik Schwartz, and Elad Shulman.
\newblock {ARKitScenes}: A diverse real-world dataset for {3D} indoor scene understanding using mobile {RGB-D} data.
\newblock In \emph{Proceedings of the Neural Information Processing Systems Track on Datasets and Benchmarks}, 2021.

\bibitem[Calli et~al.(2015)Calli, Walsman, Singh, Srinivasa, Abbeel, and Dollar]{calli2015ycb}
Berk Calli, Aaron Walsman, Arjun Singh, Siddhartha Srinivasa, Pieter Abbeel, and Aaron~M. Dollar.
\newblock Benchmarking in manipulation research: Using the {Yale-CMU-Berkeley} object and model set.
\newblock \emph{IEEE Robotics \& Automation Magazine}, 22\penalty0 (3):\penalty0 36--52, 2015.

\bibitem[Chan et~al.(2025)Chan, Chowdhury, Jaffe, Aung, Sherburn, Mays, Starace, Liu, Maksin, Patwardhan, Madry, and Weng]{chan2025mlebench}
Jun~Shern Chan, Neil Chowdhury, Oliver Jaffe, James Aung, Dane Sherburn, Evan Mays, Giulio Starace, Kevin Liu, Leon Maksin, Tejal Patwardhan, Aleksander Madry, and Lilian Weng.
\newblock {MLE-bench}: Evaluating machine learning agents on machine learning engineering.
\newblock In \emph{International Conference on Learning Representations (ICLR)}, 2025.

\bibitem[Chen et~al.(2026)Chen, Xia, Peng, Zhang, Jing, Ma, Qian, Cheng, Jiao, Zhou, Qu, Ye, Zhang, Wang, Zeng, Chen, Yang, Zeng, Luo, Wang, Liu, Yuille, Shi, Zheng, Li, Jiang, and Chen]{chen2026agenticreal2sim}
Guanxiong Chen, Qianjun Xia, Jiawei Peng, Heng Zhang, Pengyu Jing, Bole Ma, Justin Qian, Yixian Cheng, Ziyi Jiao, Bingyang Zhou, Yiduo Qu, Luoxin Ye, Kaifeng Zhang, Kunyi Wang, Weijia Zeng, Yunuo Chen, Pengzhi Yang, Ziqiu Zeng, Siyuan Luo, Huamin Wang, Chao Liu, Alan Yuille, Fan Shi, Changxi Zheng, Yunzhu Li, Chenfanfu Jiang, and Peter~Yichen Chen.
\newblock Agentic {Real2Sim}: Physics-based world modeling with vision-language agents.
\newblock \emph{arXiv preprint arXiv:2607.19190}, 2026.

\bibitem[Chen et~al.(2024)Chen, Walsman, Memmel, Mo, Fang, Fox, and Gupta]{chen2024urdformer}
Zoey Chen, Aaron Walsman, Marius Memmel, Kaichun Mo, Alex Fang, Dieter Fox, and Abhishek Gupta.
\newblock {URDFormer}: A pipeline for constructing articulated simulation environments from real-world images.
\newblock In \emph{Proceedings of Robotics: Science and Systems (RSS)}, 2024.

\bibitem[Dai et~al.(2024)Dai, Wong, Jiang, Wang, Gokmen, Zhang, Wu, and Fei-Fei]{dai2024acdc}
Tianyuan Dai, Josiah Wong, Yunfan Jiang, Chen Wang, Cem Gokmen, Ruohan Zhang, Jiajun Wu, and Li Fei-Fei.
\newblock Automated creation of digital cousins for robust policy learning.
\newblock In \emph{Proceedings of the Conference on Robot Learning (CoRL)}, pages 4912--4943, 2024.

\bibitem[Gu et~al.(2025)Gu, Huang, Je, Yang, and Guibas]{gu2025blendergym}
Yunqi Gu, Ian Huang, Jihyeon Je, Guandao Yang, and Leonidas Guibas.
\newblock {BlenderGym}: Benchmarking foundational model systems for graphics editing.
\newblock In \emph{Proceedings of the IEEE/CVF Conference on Computer Vision and Pattern Recognition (CVPR)}, pages 18574--18583, 2025.

\bibitem[Hollis et~al.(2026)Hollis, Fan, and Yang]{hollis2026sceneagent}
Luke Hollis, Tianxing Fan, and Heng Yang.
\newblock {SceneAgent}: An agentic pipeline from {3D} and {4D} captures to simulation environments.
\newblock \emph{arXiv preprint arXiv:2610.34745}, 2026.

\bibitem[Hu et~al.(2024)Hu, Iscen, Jain, Kipf, Yue, Ross, Schmid, and Fathi]{hu2024scenecraft}
Ziniu Hu, Ahmet Iscen, Aashi Jain, Thomas Kipf, Yisong Yue, David~A. Ross, Cordelia Schmid, and Alireza Fathi.
\newblock {SceneCraft}: An {LLM} agent for synthesizing {3D} scenes as {Blender} code.
\newblock In \emph{Proceedings of the International Conference on Machine Learning (ICML)}, pages 19252--19282, 2024.

\bibitem[Jain et~al.(2026)Jain, Zhang, Arora, Chen, Torne, Irshad, Zakharov, Wang, Levine, Finn, Ma, Shah, Gupta, and Pertsch]{jain2026polaris}
Arhan Jain, Mingtong Zhang, Kanav Arora, William Chen, Marcel Torne, Muhammad~Zubair Irshad, Sergey Zakharov, Yue Wang, Sergey Levine, Chelsea Finn, Wei-Chiu Ma, Dhruv Shah, Abhishek Gupta, and Karl Pertsch.
\newblock {PolaRiS}: Scalable real-to-sim evaluations for generalist robot policies.
\newblock In \emph{Proceedings of Robotics: Science and Systems (RSS)}, 2026.

\bibitem[Jimenez et~al.(2024)Jimenez, Yang, Wettig, Yao, Pei, Press, and Narasimhan]{jimenez2024swebench}
Carlos~E. Jimenez, John Yang, Alexander Wettig, Shunyu Yao, Kexin Pei, Ofir Press, and Karthik Narasimhan.
\newblock {SWE-bench}: Can language models resolve real-world {GitHub} issues?
\newblock In \emph{International Conference on Learning Representations (ICLR)}, 2024.

\bibitem[Khazatsky et~al.(2024)Khazatsky, Pertsch, Nair, Balakrishna, Dasari, Karamcheti, Nasiriany, Srirama, Chen, Ellis, et~al.]{khazatsky2024droid}
Alexander Khazatsky, Karl Pertsch, Suraj Nair, Ashwin Balakrishna, Sudeep Dasari, Siddharth Karamcheti, Soroush Nasiriany, Mohan~Kumar Srirama, Lawrence~Yunliang Chen, Kirsty Ellis, et~al.
\newblock {DROID}: A large-scale in-the-wild robot manipulation dataset.
\newblock In \emph{Proceedings of Robotics: Science and Systems (RSS)}, 2024.

\bibitem[Le et~al.(2025)Le, Xie, Liang, Wang, Yang, Ma, Vedder, Krishna, Jayaraman, and Eaton]{le2025articulateanything}
Long Le, Jason Xie, William Liang, Hung-Ju Wang, Yue Yang, Yecheng~Jason Ma, Kyle Vedder, Arjun Krishna, Dinesh Jayaraman, and Eric Eaton.
\newblock {Articulate-Anything}: Automatic modeling of articulated objects via a vision-language foundation model.
\newblock In \emph{International Conference on Learning Representations (ICLR)}, 2025.

\bibitem[Li et~al.(2025)Li, Wang, Gu, Chang, and Peng]{li-etal-2025-metal}
Bingxuan Li, Yiwei Wang, Jiuxiang Gu, Kai-Wei Chang, and Nanyun Peng.
\newblock {METAL}: A multi-agent framework for chart generation with test-time scaling.
\newblock In \emph{Proceedings of the 63rd Annual Meeting of the {A}ssociation for {C}omputational {L}inguistics (Volume 1: Long Papers)}, pages 30054--30069, Vienna, Austria, 2025. Association for Computational Linguistics.

\bibitem[Li et~al.(2026{\natexlab{a}})Li, Song, Wu, Yao, Zhang, and Zhang]{li2026motormind}
Bingxuan Li, Siqi Song, Yizhuo Wu, Jiarui Yao, Tong Zhang, and Huan Zhang.
\newblock Motormind: Scaffolding general vision language models for zero-shot robot manipulation.
\newblock \emph{arXiv preprint arXiv:2609.38078}, 2026{\natexlab{a}}.

\bibitem[Li et~al.(2023)Li, Zhang, Wong, Gokmen, Srivastava, Mart{\'\i}n-Mart{\'\i}n, Wang, Levine, Lingelbach, Sun, Anvari, Hwang, Sharma, Aydin, Bansal, Hunter, Kim, Lou, Matthews, Villa-Renteria, Tang, Tang, Xia, Savarese, Gweon, Liu, Wu, and Fei-Fei]{li2023behavior1k}
Chengshu Li, Ruohan Zhang, Josiah Wong, Cem Gokmen, Sanjana Srivastava, Roberto Mart{\'\i}n-Mart{\'\i}n, Chen Wang, Gabrael Levine, Michael Lingelbach, Jiankai Sun, Mona Anvari, Minjune Hwang, Manasi Sharma, Arman Aydin, Dhruva Bansal, Samuel Hunter, Kyu-Young Kim, Alan Lou, Caleb~R. Matthews, Ivan Villa-Renteria, Jerry~Huayang Tang, Claire Tang, Fei Xia, Silvio Savarese, Hyowon Gweon, Karen Liu, Jiajun Wu, and Li Fei-Fei.
\newblock {BEHAVIOR-1K}: A benchmark for embodied {AI} with 1,000 everyday activities and realistic simulation.
\newblock In \emph{Proceedings of the Conference on Robot Learning (CoRL)}, pages 80--93, 2023.

\bibitem[Li et~al.(2026{\natexlab{b}})Li, Fu, Cong, Li, Huang, Jiang, He, Liang, Fu, Lu, Sridhar, Smith, Konidaris, and Li]{li2026deform360}
Hongyu Li, Wanjia Fu, Xiaoyan Cong, Zekun Li, Binghao Huang, Hanxiao Jiang, Xintong He, Yiqing Liang, Rao Fu, Tao Lu, Srinath Sridhar, Kevin~A. Smith, George Konidaris, and Yunzhu Li.
\newblock {Deform360}: A massive multi-view visuotactile dataset for deformable world models.
\newblock In \emph{Proceedings of the European Conference on Computer Vision (ECCV)}, pages 152--172, 2026{\natexlab{b}}.

\bibitem[Li et~al.(2024)Li, Hsu, Gu, Mees, Pertsch, Walke, Fu, Lunawat, Sieh, Kirmani, Levine, Wu, Finn, Su, Vuong, and Xiao]{li2024simpler}
Xuanlin Li, Kyle Hsu, Jiayuan Gu, Oier Mees, Karl Pertsch, Homer~Rich Walke, Chuyuan Fu, Ishikaa Lunawat, Isabel Sieh, Sean Kirmani, Sergey Levine, Jiajun Wu, Chelsea Finn, Hao Su, Quan Vuong, and Ted Xiao.
\newblock Evaluating real-world robot manipulation policies in simulation.
\newblock In \emph{Proceedings of the Conference on Robot Learning (CoRL)}, pages 3705--3728, 2024.

\bibitem[Li et~al.(2026{\natexlab{c}})Li, Feng, Sun, Chen, Ren, Yang, Xu, Wu, Cheng, and Xu]{li2026agenticrsr}
Yihan Li, Yating Feng, Shengjiu Sun, Jianing Chen, Hao Ren, Bowen Yang, Weisheng Xu, Qiwei Wu, Hui Cheng, and Renjing Xu.
\newblock Agentic {RSR}: Real-to-sim-to-real through scene reconstruction and execution-grounded robot policies.
\newblock \emph{arXiv preprint arXiv:2610.10479}, 2026{\natexlab{c}}.

\bibitem[Mandi et~al.(2025)Mandi, Weng, Bauer, and Song]{mandi2025real2code}
Zhao Mandi, Yijia Weng, Dominik Bauer, and Shuran Song.
\newblock {Real2Code}: Reconstruct articulated objects via code generation.
\newblock In \emph{International Conference on Learning Representations (ICLR)}, 2025.

\bibitem[Meng et~al.(2025)Meng, Liao, Tan, Lu, Shao, Zhang, Cheng, Li, and Luo]{meng2024phygenbench}
Fanqing Meng, Jiaqi Liao, Xinyu Tan, Quanfeng Lu, Wenqi Shao, Kaipeng Zhang, Yu Cheng, Dianqi Li, and Ping Luo.
\newblock Towards world simulator: Crafting physical commonsense-based benchmark for video generation.
\newblock In \emph{Proceedings of the International Conference on Machine Learning (ICML)}, pages 43781--43806, 2025.

\bibitem[Nasiriany et~al.(2024)Nasiriany, Maddukuri, Zhang, Parikh, Lo, Joshi, Mandlekar, and Zhu]{nasiriany2024robocasa}
Soroush Nasiriany, Abhiram Maddukuri, Lance Zhang, Adeet Parikh, Aaron Lo, Abhishek Joshi, Ajay Mandlekar, and Yuke Zhu.
\newblock {RoboCasa}: Large-scale simulation of everyday tasks for generalist robots.
\newblock In \emph{Proceedings of Robotics: Science and Systems (RSS)}, 2024.

\bibitem[Ning et~al.(2026)Ning, Tieu, Fu, Wei, Li, Bei, Zou, Ai, Liu, Li, et~al.]{ning2026code}
Xuying Ning, Katherine Tieu, Dongqi Fu, Tianxin Wei, Zihao Li, Yuanchen Bei, Jiaru Zou, Mengting Ai, Zhining Liu, Ting-Wei Li, et~al.
\newblock Code as agent harness.
\newblock \emph{arXiv preprint arXiv:2605.18747}, 2026.

\bibitem[{NVIDIA}(2025)]{isaacsim}
{NVIDIA}.
\newblock {NVIDIA} {Isaac} {Sim}.
\newblock \url{https://developer.nvidia.com/isaac/sim}, 2025.

\bibitem[Tang et~al.(2026)Tang, Zhang, Yang, Yan, Zhou, Mao, Han, Cao, Xu, He, Fu, Feng, and Huang]{tang2026video2world}
Jinzhou Tang, Zijun Zhang, Jing Yang, Yuchen Yan, Kun Zhou, Lingjun Mao, Ruobing Han, Jinglin Cao, Wenpeng Xu, Lukun He, Minghao Fu, Fan Feng, and Biwei Huang.
\newblock {Video2World}: Benchmarking coding agents for interactive world modeling from embodied videos.
\newblock \emph{arXiv preprint arXiv:2610.04432}, 2026.

\bibitem[Todorov et~al.(2012)Todorov, Erez, and Tassa]{todorov2012mujoco}
Emanuel Todorov, Tom Erez, and Yuval Tassa.
\newblock {MuJoCo}: A physics engine for model-based control.
\newblock In \emph{Proceedings of the IEEE/RSJ International Conference on Intelligent Robots and Systems (IROS)}, pages 5026--5033, 2012.

\bibitem[Torne~Villasevil et~al.(2024)Torne~Villasevil, Simeonov, Li, Chan, Chen, Gupta, and Agrawal]{torne2024rialto}
Marcel Torne~Villasevil, Anthony Simeonov, Zechu Li, April Chan, Tao Chen, Abhishek Gupta, and Pulkit Agrawal.
\newblock Reconciling reality through simulation: A real-to-sim-to-real approach for robust manipulation.
\newblock In \emph{Proceedings of Robotics: Science and Systems (RSS)}, 2024.

\bibitem[Wang et~al.(2026)Wang, Feng, Jiang, Tian, Yan, Shen, Lyu, Wang, Zhou, Wang, Pang, Xiang, Gao, Shen, and Zhang]{wang2026gauge}
Shuai Wang, Yaxin Feng, Xuekun Jiang, Shihan Tian, Ningyu Yan, Xing Shen, Chaoyang Lyu, Hui Wang, Yunsong Zhou, Hanqing Wang, Jiangmiao Pang, Yang Xiang, Xing Gao, Chunhua Shen, and Weinan Zhang.
\newblock {GAUGE}: A measurement-grounded benchmark for physical fidelity in simulation engines and video world models.
\newblock \emph{arXiv preprint arXiv:2608.05948}, 2026.

\bibitem[Wang et~al.(2004)Wang, Bovik, Sheikh, and Simoncelli]{wang2004ssim}
Zhou Wang, Alan~C. Bovik, Hamid~R. Sheikh, and Eero~P. Simoncelli.
\newblock Image quality assessment: From error visibility to structural similarity.
\newblock \emph{IEEE Transactions on Image Processing}, 13\penalty0 (4):\penalty0 600--612, 2004.

\bibitem[Xia et~al.(2025)Xia, Su, Memmel, Jain, Yu, Mbiziwo-Tiapo, Farhadi, Gupta, Wang, and Ma]{xia2025drawer}
Hongchi Xia, Entong Su, Marius Memmel, Arhan Jain, Raymond Yu, Numfor Mbiziwo-Tiapo, Ali Farhadi, Abhishek Gupta, Shenlong Wang, and Wei-Chiu Ma.
\newblock {DRAWER}: Digital reconstruction and articulation with environment realism.
\newblock In \emph{Proceedings of the IEEE/CVF Conference on Computer Vision and Pattern Recognition (CVPR)}, pages 21771--21782, 2025.

\bibitem[Xu et~al.(2026)Xu, Wan, Su, Su, Tang, Zhou, Zhang, Xiong, Luo, Ding, Chen, and Chen]{xu2026worldmirror}
Tianling Xu, Weijie Wan, Honghao Su, Kailun Su, Junyuan Tang, Huichi Zhou, Haozheng Zhang, Qi Xiong, Ping Luo, Wenbo Ding, Tianxing Chen, and Yue Chen.
\newblock {WorldMirror}: Agentic real-to-sim generation of interactive worlds from in-the-wild robot demonstrations.
\newblock \emph{arXiv preprint arXiv:2610.31834}, 2026.

\bibitem[Ying et~al.(2026)Ying, Liu, Sigal, and Mian]{ying2026scintbench}
Wendi Ying, Daochang Liu, Leonid Sigal, and Ajmal~Saeed Mian.
\newblock {ScIntBench}: Physical interaction plausibility in {3D} scene generation.
\newblock \emph{arXiv preprint arXiv:2610.37326}, 2026.

\end{thebibliography}
}

\clearpage
\appendix
\section*{Supplementary Material}

\subsection*{Contents}
\begingroup
\newcommand{\useSecondTitlePart}[2]{#2}
\newcommand{\supptitle}[1]{{\let\texorpdfstring\useSecondTitlePart\nameref*{#1}}}
\newcommand{\suppentry}[1]{%
  \hyperref[#1]{\ref*{#1}.} & \hyperref[#1]{\supptitle{#1}} &
  \hyperref[#1]{\pageref*{#1}}\\}
\noindent\begin{tabular*}{\columnwidth}{@{}l@{\enspace}l@{\extracolsep{\fill}}r@{}}
\suppentry{sec:supp-results}
\suppentry{sec:supp-data}
\suppentry{sec:supp-rooms}
\suppentry{sec:supp-interaction}
\suppentry{sec:supp-controls}
\suppentry{sec:supp-prompts}
\suppentry{sec:supp-qual}
\suppentry{sec:supp-repro}
\suppentry{sec:supp-robust}
\end{tabular*}\par\endgroup

\renewcommand{\pp}[2]{\begin{tabular}[c]{@{}c@{}}#1\\[-0.35ex]\textcolor{black!78}{#2}\end{tabular}}
\setcounter{figure}{0}\setcounter{table}{0}\renewcommand{\thefigure}{S\arabic{figure}}\renewcommand{\thetable}{S\arabic{table}}

\renewcommand{\dbltopfraction}{0.95}\renewcommand{\topfraction}{0.95}\renewcommand{\textfraction}{0.05}\setcounter{dbltopnumber}{3}\setcounter{topnumber}{3}

\section{Detailed results}
\label{sec:supp-results}
\begin{figure*}[!t]
  \centering
  \includegraphics[width=\linewidth]{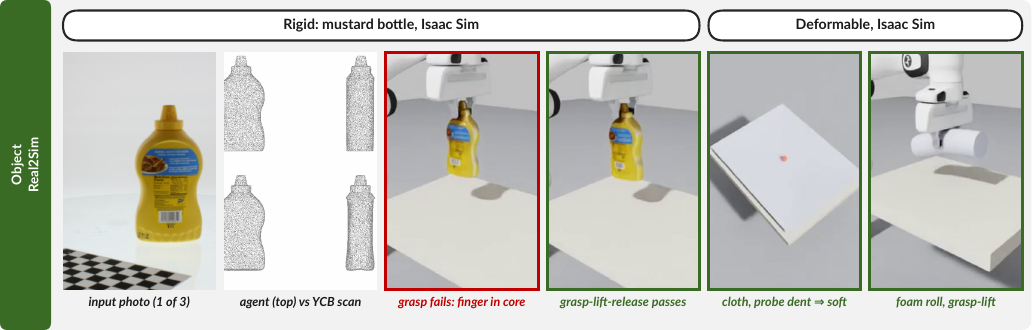}
  \caption{\textbf{Object Real2Sim.} Left: from three photos, an agent builds a mustard bottle; its sampled surface (top) is compared with the YCB scan (bottom), and the evaluator grasps, lifts and releases it. Right: a cloth dents under the softness probe, and a foam roll is grasped and lifted.}
  \label{fig:objects}
\end{figure*}

\begin{figure*}[!t]
  \centering
  \includegraphics[width=\linewidth]{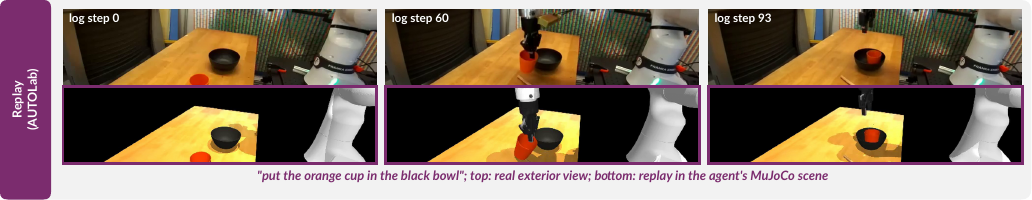}
  \caption{\textbf{Demonstration Real2Sim.} The real exterior view (top) and the recorded motion replayed open loop in an agent's MuJoCo scene (bottom), at three steps of the log.}
  \label{fig:demo}
\end{figure*}

\begin{figure}[!htb]
  \centering
  \includegraphics[width=\linewidth]{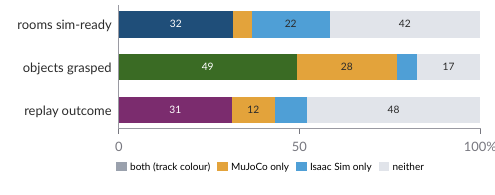}
  \caption{\textbf{Each engine trips agents differently.} For each public agent--item pair, we record whether each engine reaches the endpoint in any of the three sessions. The endpoints are simulation-readiness for rooms, a successful grasp for the 21 grasp-eligible YCB objects (126 agent--object pairs) and the labelled end state (M3) for demonstrations. A full replay pass also requires M1 and M2.}
  \label{fig:res_engines}
\end{figure}

\begin{figure*}[!t]
  \centering
  \includegraphics[width=\linewidth]{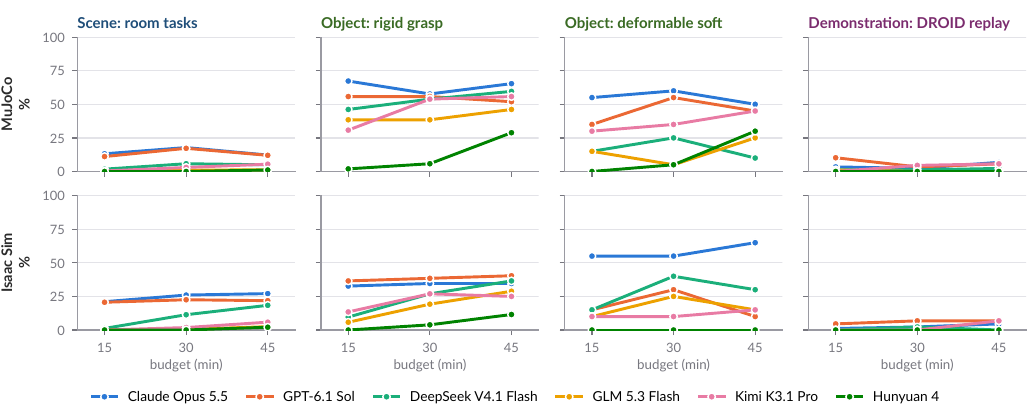}
  \caption{\textbf{Results by time budget.} Each point uses one session per eligible item at the indicated budget, for one agent and engine. From left to right: mean room task pass rate on 86 public ARKit rooms, grasp pass rate on 52 rigid objects (21 public YCB and 31 private), softness pass rate on 20 public deformables, and replay pass rate on 88 public DROID episodes. Model colours match \cref{tab:main}.}
  \label{fig:budget}
\end{figure*}

Main results on public items only (\cref{tab:main_public}) and on private items only (\cref{tab:main_private}), per-track results with every metric (\cref{tab:scene,tab:objects,tab:demo,tab:demo-appearance}), engine agreement (\cref{fig:res_engines}), results by time budget (\cref{fig:budget}) and qualitative examples (\cref{fig:objects,fig:demo}).


\noindent\textbf{Room tasks and the readiness gates.} Robot tasks run in every room that loads, but they count toward the score only in simulation-ready rooms; a room that fails any readiness gate scores zero on its whole catalog. \Cref{tab:tasks} pools task outcomes from selected public-room sessions in which the room loaded, including rooms that failed a readiness gate. Approach is the most frequently successful task, with 71.1\% of rows passing in MuJoCo and 67.7\% in Isaac Sim. On the task types that both engines run, Claude Opus~5.5 and GPT-6.1 Sol pass 30.9\% and 31.4\% of pooled rows in MuJoCo and 27.4\% and 24.2\% in Isaac Sim, respectively. Counting only push, open, pick, pour, cloth lift and chains, their rates fall to 5.8\% and 6.2\% in MuJoCo and 2.4\% and 2.1\% in Isaac Sim. Across agents, the mean room task pass rate in simulation-ready rooms ranges from 21\% to 36\%. The higher Isaac Sim room Interaction scores for the two leading agents in \cref{tab:main} reflect the larger share of their rooms that pass the readiness gates.

\noindent\textbf{Object profiles.} In \cref{fig:res_agents}, the shape and size axes use the 30 public YCB objects at 45 minutes. Shape is the surface F-score at \SI{5}{mm}. Size accuracy is $\max(0,1-e)$ for each object with relative size error $e$. Each axis averages objects within each engine and then averages the two engine means on a 0--100 scale. Across all three budgets on 20 deformables, Claude Opus~5.5 passes softness in 33 of 60 MuJoCo sessions and 35 of 60 Isaac Sim sessions.

\noindent\textbf{Opening and manipulation failures.} Across all public rooms that load, robots succeed at pushing in 1.2--2.6\% of attempts, opening in 0.4--5.1\% and multi-step chains in 2.5--4.2\%. Of 3,213 opening attempts across both engines, 1,267 targets have a joint and 800 have a handle, and only 89 open.

\begin{table*}[!t]
  \centering
  \footnotesize
  \setlength{\tabcolsep}{2.6pt}
  \resizebox{\linewidth}{!}{
\begin{tabular}{@{}lcccccc@{\hspace{6pt}}cccc@{\hspace{6pt}}cccc@{\hspace{6pt}}c@{\hspace{6pt}}c@{}}
    \toprule
     & \multicolumn{6}{c}{\textbf{Layout}} & \multicolumn{4}{c}{\textbf{Appearance}} & \multicolumn{4}{c}{\textbf{Geometry}} & \multicolumn{1}{c}{\textbf{Dynamic}} & \multicolumn{1}{c}{\textbf{Interaction}} \\
    \cmidrule(lr){2-7}\cmidrule(lr){8-11}\cmidrule(lr){12-15}\cmidrule(lr){16-16}\cmidrule(lr){17-17}
    Agent & Recall$\uparrow$ & Size\,\%$\downarrow$ & Ctr.\,m$\downarrow$ & Fit\,m$\downarrow$ & Dist.\,m$\downarrow$ & Type\,\%$\uparrow$ & PSNR$\uparrow$ & SSIM$\uparrow$ & Depth\,m$\downarrow$ & Miss\,\%$\downarrow$ & CD\,m$\downarrow$ & RMSE\,m$\downarrow$ & F@5$\uparrow$ & F@10$\uparrow$ & Valid\,\%$\uparrow$ & Tasks\,\%$\uparrow$ \\
    \midrule
    \grouprow{17}{MuJoCo}
    \mdot{mOpus}Claude Opus 5.5 & \pp{\underline{0.56}}{0.65} & \pp{\textbf{38}}{\textbf{20}} & \pp{\underline{0.79}}{1.09} & \pp{\underline{0.78}}{1.04} & \pp{\underline{0.65}}{0.85} & \shade{accscene}{34}{\pp{\underline{76}}{\underline{82}}} & \pp{\textbf{10.4}}{\underline{9.6}} & \pp{\textbf{0.36}}{\underline{0.31}} & \pp{\underline{0.55}}{\textbf{0.46}} & \pp{0.8}{\textbf{0.0}} & \pp{\underline{0.30}}{0.34} & \pp{\underline{0.49}}{0.63} & \pp{\underline{0.21}}{0.20} & \pp{\underline{0.35}}{\underline{0.34}} & \shade{accscene}{43}{\pp{\underline{95}}{\underline{86}}} & \shade{accscene}{5}{\pp{\textbf{12}}{\textbf{20}}} \\
    \mdot{mSol}GPT-6.1 Sol & \pp{\textbf{0.66}}{\textbf{0.72}} & \pp{\underline{38}}{\underline{24}} & \pp{\textbf{0.56}}{\textbf{0.60}} & \pp{\textbf{0.58}}{\textbf{0.64}} & \pp{\textbf{0.50}}{\underline{0.57}} & \shade{accscene}{35}{\pp{\textbf{77}}{\textbf{92}}} & \pp{\underline{9.6}}{\textbf{9.6}} & \pp{\underline{0.32}}{\textbf{0.33}} & \pp{\textbf{0.45}}{0.56} & \pp{1.4}{0.4} & \pp{\textbf{0.25}}{0.33} & \pp{\textbf{0.44}}{0.53} & \pp{\textbf{0.24}}{\textbf{0.22}} & \pp{\textbf{0.41}}{\textbf{0.38}} & \shade{accscene}{45}{\pp{\textbf{100}}{\textbf{100}}} & \shade{accscene}{5}{\pp{\underline{12}}{15}} \\
    \mdot{mDeepSeek}DeepSeek V4.1 Flash & \pp{0.51}{\underline{0.69}} & \pp{61}{37} & \pp{1.08}{1.50} & \pp{1.03}{1.10} & \pp{0.86}{0.96} & \shade{accscene}{31}{\pp{68}{82}} & \pp{8.0}{8.8} & \pp{0.27}{0.29} & \pp{0.57}{0.56} & \pp{\textbf{0.4}}{\underline{0.0}} & \pp{0.38}{0.32} & \pp{0.60}{0.56} & \pp{0.15}{0.19} & \pp{0.26}{0.32} & \shade{accscene}{16}{\pp{35}{50}} & \shade{accscene}{2}{\pp{5}{13}} \\
    \mdot{mGLM}GLM 5.3 Flash & \pp{0.25}{0.47} & \pp{80}{30} & \pp{1.35}{\underline{0.80}} & \pp{1.34}{\underline{0.67}} & \pp{1.01}{\textbf{0.55}} & \shade{accscene}{17}{\pp{37}{68}} & \pp{4.5}{8.3} & \pp{0.15}{0.28} & \pp{0.61}{\underline{0.50}} & \pp{4.4}{0.1} & \pp{0.43}{\underline{0.28}} & \pp{0.69}{\underline{0.52}} & \pp{0.07}{0.18} & \pp{0.13}{0.32} & \shade{accscene}{3}{\pp{6}{29}} & \shade{accscene}{1}{\pp{1}{11}} \\
    \mdot{mKimi}Kimi K3.1 Pro & \pp{0.54}{0.61} & \pp{61}{29} & \pp{1.02}{0.85} & \pp{0.88}{0.84} & \pp{0.75}{0.77} & \shade{accscene}{31}{\pp{69}{82}} & \pp{7.7}{7.7} & \pp{0.25}{0.25} & \pp{0.57}{0.50} & \pp{1.4}{0.3} & \pp{0.34}{\textbf{0.23}} & \pp{0.59}{\textbf{0.47}} & \pp{0.16}{\underline{0.22}} & \pp{0.26}{0.34} & \shade{accscene}{10}{\pp{22}{57}} & \shade{accscene}{2}{\pp{5}{\underline{16}}} \\
    \mdot{mHunyuan}Hunyuan 4 & \pp{0.13}{0.03} & \pp{65}{35} & \pp{1.54}{1.53} & \pp{1.15}{1.50} & \pp{1.03}{0.95} & \shade{accscene}{9}{\pp{19}{7}} & \pp{2.3}{0.7} & \pp{0.08}{0.02} & \pp{0.76}{0.85} & \pp{\underline{0.7}}{8.9} & \pp{0.43}{0.43} & \pp{0.66}{0.78} & \pp{0.03}{0.02} & \pp{0.06}{0.03} & \shade{accscene}{3}{\pp{6}{0}} & \shade{accscene}{0}{\pp{1}{0}} \\
    \grouprow{17}{Isaac Sim}
    \mdot{mOpus}Claude Opus 5.5 & \pp{0.57}{\underline{0.76}} & \pp{\textbf{46}}{\underline{35}} & \pp{\textbf{0.78}}{\textbf{0.81}} & \pp{\underline{0.75}}{\underline{0.90}} & \pp{\textbf{0.55}}{0.78} & \shade{accscene}{39}{\pp{\textbf{87}}{92}} & \pp{\textbf{10.5}}{\textbf{12.3}} & \pp{\textbf{0.38}}{\textbf{0.41}} & \pp{\textbf{0.53}}{0.54} & \pp{\underline{1.1}}{\textbf{0.0}} & \pp{\textbf{0.31}}{0.36} & \pp{\textbf{0.54}}{0.63} & \pp{\textbf{0.21}}{\underline{0.23}} & \pp{\textbf{0.35}}{\underline{0.39}} & \shade{accscene}{42}{\pp{\textbf{93}}{\textbf{93}}} & \shade{accscene}{12}{\pp{\textbf{27}}{\textbf{42}}} \\
    \mdot{mSol}GPT-6.1 Sol & \pp{\textbf{0.62}}{0.62} & \pp{\underline{51}}{\textbf{23}} & \pp{\underline{0.78}}{\underline{0.82}} & \pp{\textbf{0.74}}{0.99} & \pp{\underline{0.68}}{\textbf{0.70}} & \shade{accscene}{37}{\pp{82}{90}} & \pp{\underline{9.2}}{\underline{10.0}} & \pp{\underline{0.30}}{\underline{0.33}} & \pp{\underline{0.58}}{0.55} & \pp{2.1}{0.1} & \pp{0.35}{0.41} & \pp{\underline{0.54}}{0.72} & \pp{\underline{0.19}}{0.19} & \pp{\underline{0.33}}{0.33} & \shade{accscene}{40}{\pp{\underline{90}}{\underline{86}}} & \shade{accscene}{10}{\pp{\underline{22}}{\underline{29}}} \\
    \mdot{mDeepSeek}DeepSeek V4.1 Flash & \pp{\underline{0.62}}{0.74} & \pp{62}{37} & \pp{1.21}{1.38} & \pp{0.97}{1.22} & \pp{0.76}{0.97} & \shade{accscene}{38}{\pp{\underline{85}}{\textbf{98}}} & \pp{8.6}{9.3} & \pp{0.29}{0.30} & \pp{0.59}{0.56} & \pp{\textbf{0.5}}{\textbf{0.0}} & \pp{0.40}{0.35} & \pp{0.66}{\underline{0.50}} & \pp{0.18}{0.20} & \pp{0.31}{0.34} & \shade{accscene}{29}{\pp{64}{57}} & \shade{accscene}{8}{\pp{18}{24}} \\
    \mdot{mGLM}GLM 5.3 Flash & \pp{0.37}{0.63} & \pp{80}{37} & \pp{1.41}{1.59} & \pp{1.20}{\textbf{0.90}} & \pp{1.00}{0.89} & \shade{accscene}{23}{\pp{51}{91}} & \pp{4.2}{5.5} & \pp{0.08}{0.08} & \pp{0.66}{\textbf{0.49}} & \pp{7.2}{\textbf{0.0}} & \pp{0.42}{\underline{0.32}} & \pp{0.73}{0.54} & \pp{0.09}{0.20} & \pp{0.17}{0.34} & \shade{accscene}{4}{\pp{9}{7}} & \shade{accscene}{1}{\pp{2}{2}} \\
    \mdot{mKimi}Kimi K3.1 Pro & \pp{0.52}{\textbf{0.78}} & \pp{56}{43} & \pp{1.15}{0.94} & \pp{0.98}{0.93} & \pp{0.83}{\underline{0.71}} & \shade{accscene}{31}{\pp{68}{\underline{97}}} & \pp{6.7}{9.2} & \pp{0.22}{0.30} & \pp{0.59}{\underline{0.50}} & \pp{1.3}{\underline{0.0}} & \pp{\underline{0.34}}{\textbf{0.26}} & \pp{0.55}{\textbf{0.38}} & \pp{0.14}{\textbf{0.24}} & \pp{0.24}{\textbf{0.42}} & \shade{accscene}{8}{\pp{17}{21}} & \shade{accscene}{3}{\pp{6}{6}} \\
    \mdot{mHunyuan}Hunyuan 4 & \pp{0.13}{0.18} & \pp{56}{40} & \pp{1.31}{1.17} & \pp{1.15}{0.94} & \pp{1.01}{0.84} & \shade{accscene}{7}{\pp{16}{28}} & \pp{2.1}{3.1} & \pp{0.07}{0.11} & \pp{0.67}{0.78} & \pp{1.7}{7.0} & \pp{0.43}{0.48} & \pp{0.78}{0.72} & \pp{0.03}{0.05} & \pp{0.06}{0.09} & \shade{accscene}{3}{\pp{7}{14}} & \shade{accscene}{1}{\pp{2}{0}} \\
    \bottomrule
\end{tabular}
 }
  \caption{\textbf{Detailed results on Scene Real2Sim} (45-minute session; means, medians for errors). Layout: annotated objects matched after registration (Recall), relative size error of matched objects (Size), centre error in the room frame (Ctr.) and after a furniture fit (Fit), pairwise distance error (Dist.), and objects given the right body type, rigid or deformable (Type). Appearance: PSNR, SSIM, depth error and missed-ray share at the source cameras. Geometry: Chamfer distance, RMSE and F-score at 5 and 10\,cm between the submitted scene cloud and the available reference point cloud. Dynamic: rooms passing the passive and drop rollouts (Valid). Interaction: room task pass rate over the frozen catalog, both robots, chains included (Tasks). Each cell: public items above, private$^\ast$ items below in grey; one value where a metric applies to one split only. Rates are shaded darker the higher the public value. $^\ast$Private: our own captures, never released.}
  \label{tab:scene}
\end{table*}

\begin{table*}[!t]
  \centering
  \footnotesize
  \setlength{\tabcolsep}{2.6pt}
  \resizebox{\linewidth}{!}{
\begin{tabular}{@{}lccccc@{\hspace{6pt}}cccc@{\hspace{6pt}}ccc@{\hspace{6pt}}c@{}}
    \toprule
     & \multicolumn{5}{c}{\textbf{Geometry}} & \multicolumn{4}{c}{\textbf{Dynamic}} & \multicolumn{3}{c}{\textbf{Material}} & \multicolumn{1}{c}{\textbf{Interaction}} \\
    \cmidrule(lr){2-6}\cmidrule(lr){7-10}\cmidrule(lr){11-13}\cmidrule(lr){14-14}
    Agent & Size\,\%$\downarrow$ & CD\,mm$\downarrow$ & CD$_\mathrm{sf}$\,mm$\downarrow$ & RMSE\,mm$\downarrow$ & F@5$\uparrow$ & Mass\,\%$\downarrow$ & Valid\,\%$\uparrow$ & Ready\,\%$\uparrow$ & Drift\,mm$\downarrow$ & Soft\,\%$\uparrow$ & Dent\,mm & Stiff.\,N/m & Grasp\,\%$\uparrow$ \\
    \midrule
    \grouprow{14}{MuJoCo}
    \mdot{mOpus}Claude Opus 5.5 & \pp{\textbf{10}}{\textbf{10}} & \pp{\textbf{3.7}}{4.8} & \pp{\underline{2.7}}{4.2} & \pp{\textbf{5.0}}{6.2} & \pp{\textbf{0.67}}{\underline{0.65}} & \pp{\textbf{13}}{\blank} & \shade{accobject}{37}{\pp{\textbf{82}}{\textbf{100}}} & \shade{accobject}{37}{\pp{\textbf{82}}{\textbf{100}}} & \pp{0.22}{0.20} & \shade{accobject}{22}{\pp{\textbf{50}}{\blank}} & \pp{2.8}{\blank} & \pp{361}{\blank} & \shade{accobject}{34}{\pp{\textbf{76}}{\textbf{58}}} \\
    \mdot{mSol}GPT-6.1 Sol & \pp{17}{\underline{12}} & \pp{6.9}{5.5} & \pp{\textbf{2.4}}{4.2} & \pp{8.1}{7.3} & \pp{0.56}{0.60} & \pp{35}{\blank} & \shade{accobject}{32}{\pp{\underline{72}}{\textbf{100}}} & \shade{accobject}{32}{\pp{\underline{72}}{\textbf{100}}} & \pp{\textbf{0.01}}{\textbf{0.00}} & \shade{accobject}{20}{\pp{\underline{45}}{\blank}} & \pp{4.2}{\blank} & \pp{203}{\blank} & \shade{accobject}{30}{\pp{\underline{67}}{42}} \\
    \mdot{mDeepSeek}DeepSeek V4.1 Flash & \pp{16}{12} & \pp{\underline{4.6}}{\underline{4.2}} & \pp{3.2}{4.1} & \pp{6.9}{\textbf{5.8}} & \pp{0.58}{\textbf{0.67}} & \pp{44}{\blank} & \shade{accobject}{28}{\pp{62}{\textbf{100}}} & \shade{accobject}{28}{\pp{62}{\textbf{100}}} & \pp{0.07}{0.10} & \shade{accobject}{4}{\pp{10}{\blank}} & \pp{0.0}{\blank} & \pp{325}{\blank} & \shade{accobject}{34}{\pp{\textbf{76}}{48}} \\
    \mdot{mGLM}GLM 5.3 Flash & \pp{22}{14} & \pp{6.2}{4.5} & \pp{3.3}{\textbf{3.8}} & \pp{8.2}{6.7} & \pp{0.47}{0.54} & \pp{60}{\blank} & \shade{accobject}{27}{\pp{60}{93}} & \shade{accobject}{27}{\pp{60}{93}} & \pp{0.15}{0.51} & \shade{accobject}{11}{\pp{25}{\blank}} & \pp{0.0}{\blank} & \pp{25}{\blank} & \shade{accobject}{17}{\pp{38}{\underline{52}}} \\
    \mdot{mKimi}Kimi K3.1 Pro & \pp{\underline{12}}{13} & \pp{4.8}{5.0} & \pp{3.0}{\underline{4.1}} & \pp{\underline{5.5}}{6.9} & \pp{\underline{0.60}}{0.59} & \pp{\underline{17}}{\blank} & \shade{accobject}{31}{\pp{70}{\underline{98}}} & \shade{accobject}{31}{\pp{70}{\underline{98}}} & \pp{\underline{0.03}}{\underline{0.03}} & \shade{accobject}{20}{\pp{\underline{45}}{\blank}} & \pp{4.1}{\blank} & \pp{79}{\blank} & \shade{accobject}{28}{\pp{62}{\underline{52}}} \\
    \mdot{mHunyuan}Hunyuan 4 & \pp{17}{15} & \pp{4.9}{\textbf{3.5}} & \pp{3.2}{4.2} & \pp{6.7}{\underline{6.2}} & \pp{0.34}{0.22} & \pp{63}{\blank} & \shade{accobject}{22}{\pp{50}{47}} & \shade{accobject}{22}{\pp{50}{47}} & \pp{0.04}{0.11} & \shade{accobject}{14}{\pp{30}{\blank}} & \pp{3.0}{\blank} & \pp{604}{\blank} & \shade{accobject}{19}{\pp{43}{19}} \\
    \grouprow{14}{Isaac Sim}
    \mdot{mOpus}Claude Opus 5.5 & \pp{\textbf{10}}{\textbf{10}} & \pp{\textbf{3.3}}{\textbf{4.1}} & \pp{\underline{2.8}}{\textbf{3.9}} & \pp{\textbf{4.3}}{\textbf{5.4}} & \pp{\textbf{0.69}}{\underline{0.60}} & \pp{\textbf{11}}{\blank} & \shade{accobject}{39}{\pp{\textbf{86}}{\textbf{100}}} & \shade{accobject}{39}{\pp{\textbf{86}}{\textbf{100}}} & \pp{0.09}{0.01} & \shade{accobject}{29}{\pp{\textbf{65}}{\blank}} & \pp{4.3}{\blank} & \pp{144}{\blank} & \shade{accobject}{28}{\pp{\textbf{62}}{16}} \\
    \mdot{mSol}GPT-6.1 Sol & \pp{14}{13} & \pp{5.3}{\underline{4.9}} & \pp{3.1}{\underline{4.0}} & \pp{6.7}{6.7} & \pp{0.55}{\textbf{0.61}} & \pp{\underline{28}}{\blank} & \shade{accobject}{30}{\pp{66}{\textbf{100}}} & \shade{accobject}{30}{\pp{66}{\textbf{100}}} & \pp{\textbf{0.01}}{\textbf{0.00}} & \shade{accobject}{4}{\pp{10}{\blank}} & \pp{5.2}{\blank} & \pp{56}{\blank} & \shade{accobject}{24}{\pp{\underline{52}}{\textbf{32}}} \\
    \mdot{mDeepSeek}DeepSeek V4.1 Flash & \pp{16}{15} & \pp{4.1}{5.4} & \pp{3.2}{4.6} & \pp{6.1}{\underline{6.2}} & \pp{\underline{0.56}}{0.53} & \pp{31}{\blank} & \shade{accobject}{31}{\pp{\underline{70}}{\underline{95}}} & \shade{accobject}{31}{\pp{\underline{70}}{\underline{95}}} & \pp{0.02}{0.01} & \shade{accobject}{14}{\pp{\underline{30}}{\blank}} & \pp{4.0}{\blank} & \pp{754}{\blank} & \shade{accobject}{19}{\pp{43}{\textbf{32}}} \\
    \mdot{mGLM}GLM 5.3 Flash & \pp{14}{14} & \pp{4.2}{5.7} & \pp{3.4}{4.5} & \pp{5.9}{7.4} & \pp{0.40}{0.41} & \pp{46}{\blank} & \shade{accobject}{25}{\pp{56}{67}} & \shade{accobject}{25}{\pp{56}{67}} & \pp{0.50}{1.00} & \shade{accobject}{7}{\pp{15}{\blank}} & \pp{3.2}{\blank} & \pp{950}{\blank} & \shade{accobject}{19}{\pp{43}{\underline{19}}} \\
    \mdot{mKimi}Kimi K3.1 Pro & \pp{13}{14} & \pp{5.2}{6.1} & \pp{2.9}{4.7} & \pp{6.7}{7.4} & \pp{0.51}{0.47} & \pp{34}{\blank} & \shade{accobject}{26}{\pp{58}{93}} & \shade{accobject}{26}{\pp{58}{93}} & \pp{0.01}{0.01} & \shade{accobject}{7}{\pp{15}{\blank}} & \pp{4.6}{\blank} & \pp{120}{\blank} & \shade{accobject}{15}{\pp{33}{\underline{19}}} \\
    \mdot{mHunyuan}Hunyuan 4 & \pp{\underline{10}}{\underline{13}} & \pp{\underline{3.8}}{6.3} & \pp{\textbf{2.2}}{5.4} & \pp{\underline{4.6}}{7.9} & \pp{0.27}{0.30} & \pp{61}{\blank} & \shade{accobject}{13}{\pp{28}{45}} & \shade{accobject}{13}{\pp{28}{45}} & \pp{\underline{0.01}}{\underline{0.00}} & \shade{accobject}{0}{\pp{0}{\blank}} & \blank & \blank & \shade{accobject}{9}{\pp{19}{6}} \\
    \bottomrule
\end{tabular}
 }
  \caption{\textbf{Detailed results on Object Real2Sim} (45-minute session; means, medians for errors). Geometry: relative extent error (Size), Chamfer distance to the reference shape, absolute and scale-free (CD, CD$_\mathrm{sf}$), RMSE and F-score at 5\,mm, where a reference exists. For CD$_{\mathrm{sf}}$, centre each surface sample and scale the submission by the ratio of reference to submitted mean radius about the centroid. Rigidly align it to the reference, then compute symmetric Chamfer distance in reference-space millimetres. Dynamic: relative mass error (YCB), objects passing the rest and drop rules (Valid), simulation-ready packages (Ready) and centre drift at rest. Material (deformables): judged soft by the probe (Soft), probe dent and contact stiffness (reported). Interaction: grasp-lift-release passes over a frozen eligible set defined by the reference object: 21 of 30 public YCB and 31 of 55 private rigid objects. An oversized reconstruction of an eligible object stays in the denominator and scores zero if the grasp fails. Each cell: public items above, private$^\ast$ items below in grey; one value where a metric applies to one split only. Rates are shaded darker the higher the public value. $^\ast$Private: our own captures, never released.}
  \label{tab:objects}
\end{table*}

\begin{table}[!htb]
  \centering\footnotesize
  \resizebox{\linewidth}{!}{
\begin{tabular}{@{}lcccc@{\hspace{6pt}}c@{}}
    \toprule
     & \multicolumn{4}{c}{\textbf{Interaction}} & \multicolumn{1}{c}{\textbf{Dynamic}} \\
    \cmidrule(lr){2-5}\cmidrule(lr){6-6}
    Agent & Pass\,\%$\uparrow$ & M1\,\%$\uparrow$ & M2\,\%$\uparrow$ & M3\,\%$\uparrow$ & Settle\,mm$\downarrow$ \\
    \midrule
    \grouprow{6}{MuJoCo}
    \mdot{mOpus}Claude Opus 5.5 & \shade{accdemo}{3}{\pp{\textbf{7}}{\textbf{28}}} & \shade{accdemo}{8}{\pp{\textbf{18}}{47}} & \shade{accdemo}{27}{\pp{\textbf{60}}{\textbf{81}}} & \shade{accdemo}{21}{\pp{\underline{48}}{\underline{53}}} & \pp{0.50}{0.61} \\
    \mdot{mSol}GPT-6.1 Sol & \shade{accdemo}{3}{\pp{\underline{6}}{\textbf{28}}} & \shade{accdemo}{8}{\pp{\textbf{18}}{\underline{53}}} & \shade{accdemo}{27}{\pp{\textbf{60}}{59}} & \shade{accdemo}{24}{\pp{\textbf{53}}{\textbf{75}}} & \pp{\textbf{0.02}}{0.13} \\
    \mdot{mDeepSeek}DeepSeek V4.1 Flash & \shade{accdemo}{1}{\pp{2}{22}} & \shade{accdemo}{5}{\pp{11}{\underline{53}}} & \shade{accdemo}{20}{\pp{45}{\underline{66}}} & \shade{accdemo}{16}{\pp{36}{50}} & \pp{0.22}{\underline{0.11}} \\
    \mdot{mGLM}GLM 5.3 Flash & \shade{accdemo}{0}{\pp{0}{16}} & \shade{accdemo}{1}{\pp{2}{34}} & \shade{accdemo}{2}{\pp{5}{31}} & \shade{accdemo}{3}{\pp{6}{34}} & \pp{0.81}{\textbf{0.11}} \\
    \mdot{mKimi}Kimi K3.1 Pro & \shade{accdemo}{3}{\pp{\underline{6}}{\underline{25}}} & \shade{accdemo}{6}{\pp{\underline{12}}{\textbf{66}}} & \shade{accdemo}{22}{\pp{\underline{50}}{53}} & \shade{accdemo}{18}{\pp{41}{\textbf{75}}} & \pp{0.35}{0.11} \\
    \mdot{mHunyuan}Hunyuan 4 & \shade{accdemo}{0}{\pp{0}{0}} & \shade{accdemo}{0}{\pp{0}{0}} & \shade{accdemo}{1}{\pp{1}{0}} & \shade{accdemo}{1}{\pp{1}{0}} & \pp{\underline{0.14}}{\blank} \\
    \grouprow{6}{Isaac Sim}
    \mdot{mOpus}Claude Opus 5.5 & \shade{accdemo}{2}{\pp{\underline{5}}{12}} & \shade{accdemo}{8}{\pp{\textbf{18}}{\underline{72}}} & \shade{accdemo}{25}{\pp{\underline{56}}{34}} & \shade{accdemo}{20}{\pp{\textbf{44}}{\textbf{56}}} & \pp{\underline{0.56}}{0.00} \\
    \mdot{mSol}GPT-6.1 Sol & \shade{accdemo}{3}{\pp{\textbf{7}}{\textbf{19}}} & \shade{accdemo}{6}{\pp{12}{\textbf{75}}} & \shade{accdemo}{27}{\pp{\textbf{59}}{\textbf{47}}} & \shade{accdemo}{20}{\pp{\textbf{44}}{\underline{50}}} & \pp{\textbf{0.44}}{0.00} \\
    \mdot{mDeepSeek}DeepSeek V4.1 Flash & \shade{accdemo}{0}{\pp{0}{6}} & \shade{accdemo}{5}{\pp{11}{50}} & \shade{accdemo}{18}{\pp{40}{41}} & \shade{accdemo}{12}{\pp{26}{38}} & \pp{0.82}{\textbf{0.00}} \\
    \mdot{mGLM}GLM 5.3 Flash & \shade{accdemo}{0}{\pp{0}{0}} & \shade{accdemo}{1}{\pp{1}{22}} & \shade{accdemo}{3}{\pp{7}{19}} & \shade{accdemo}{2}{\pp{3}{12}} & \pp{3.66}{0.03} \\
    \mdot{mKimi}Kimi K3.1 Pro & \shade{accdemo}{3}{\pp{\textbf{7}}{\underline{16}}} & \shade{accdemo}{7}{\pp{\underline{15}}{59}} & \shade{accdemo}{18}{\pp{40}{\underline{44}}} & \shade{accdemo}{18}{\pp{\underline{40}}{41}} & \pp{1.77}{\underline{0.00}} \\
    \mdot{mHunyuan}Hunyuan 4 & \shade{accdemo}{0}{\pp{0}{0}} & \shade{accdemo}{0}{\pp{0}{3}} & \shade{accdemo}{0}{\pp{0}{3}} & \shade{accdemo}{0}{\pp{0}{3}} & \pp{\blank}{3.14} \\
    \bottomrule
\end{tabular}
 }
  \caption{\textbf{Demonstration interaction and dynamics} at 45 minutes. Pass requires M1, M2 and M3. Settle is median moved-object displacement before replay. Public values appear above private values.}
  \label{tab:demo}
\end{table}

\begin{table*}[!t]
  \centering\small
  \setlength{\tabcolsep}{3pt}
  \resizebox{\linewidth}{!}{
\begin{tabular}{@{}lccccccccc@{}}
    \toprule
     & \multicolumn{9}{c}{\textbf{Appearance}} \\
    \cmidrule(lr){2-10}
    Agent & Wrist PSNR$\uparrow$ & Wrist SSIM$\uparrow$ & Wrist AbsRel$\downarrow$ & Given PSNR$\uparrow$ & Given SSIM$\uparrow$ & Object PSNR$\uparrow$ & Object SSIM$\uparrow$ & Target PSNR$\uparrow$ & Target SSIM$\uparrow$ \\
    \midrule
    \grouprow{10}{MuJoCo}
    \mdot{mOpus}Claude Opus 5.5 & \pp{\underline{8.8}}{\underline{10.2}} & \pp{\underline{0.63}}{0.55} & \pp{0.53}{\blank} & \pp{\underline{8.9}}{\textbf{8.6}} & \pp{\textbf{0.37}}{\textbf{0.47}} & \pp{\underline{10.7}}{\underline{10.9}} & \pp{\underline{0.37}}{\underline{0.33}} & \pp{\underline{10.2}}{11.4} & \pp{\underline{0.39}}{\underline{0.40}} \\
    \mdot{mSol}GPT-6.1 Sol & \pp{\textbf{9.7}}{\textbf{10.5}} & \pp{\textbf{0.63}}{\textbf{0.61}} & \pp{\underline{0.52}}{\blank} & \pp{\textbf{9.2}}{6.6} & \pp{\underline{0.34}}{\underline{0.45}} & \pp{\textbf{12.2}}{\textbf{12.5}} & \pp{\textbf{0.40}}{\textbf{0.38}} & \pp{\textbf{11.7}}{\textbf{13.1}} & \pp{\textbf{0.43}}{\textbf{0.46}} \\
    \mdot{mDeepSeek}DeepSeek V4.1 Flash & \pp{8.3}{10.1} & \pp{0.58}{\underline{0.56}} & \pp{0.54}{\blank} & \pp{7.7}{\underline{7.3}} & \pp{0.29}{0.41} & \pp{9.9}{10.5} & \pp{0.30}{0.32} & \pp{9.6}{10.8} & \pp{0.32}{0.38} \\
    \mdot{mGLM}GLM 5.3 Flash & \pp{1.6}{5.8} & \pp{0.12}{0.33} & \pp{0.55}{\blank} & \pp{1.4}{4.2} & \pp{0.06}{0.23} & \pp{1.6}{6.1} & \pp{0.06}{0.17} & \pp{1.7}{6.4} & \pp{0.07}{0.22} \\
    \mdot{mKimi}Kimi K3.1 Pro & \pp{8.3}{9.8} & \pp{0.57}{0.54} & \pp{0.53}{\blank} & \pp{7.9}{6.5} & \pp{0.26}{0.37} & \pp{10.1}{10.8} & \pp{0.32}{0.30} & \pp{9.6}{\underline{11.5}} & \pp{0.35}{0.40} \\
    \mdot{mHunyuan}Hunyuan 4 & \pp{0.2}{0.0} & \pp{0.01}{0.00} & \pp{\textbf{0.45}}{\blank} & \pp{0.1}{0.0} & \pp{0.01}{0.00} & \pp{0.2}{0.0} & \pp{0.01}{0.00} & \pp{0.2}{0.0} & \pp{0.01}{0.00} \\
    \grouprow{10}{Isaac Sim}
    \mdot{mOpus}Claude Opus 5.5 & \pp{\underline{11.2}}{\underline{9.8}} & \pp{\underline{0.65}}{\underline{0.51}} & \pp{0.56}{\blank} & \pp{\underline{7.6}}{\textbf{11.0}} & \pp{\underline{0.49}}{\underline{0.56}} & \pp{\underline{12.2}}{\underline{11.8}} & \pp{\underline{0.41}}{\underline{0.35}} & \pp{\underline{12.5}}{\underline{11.9}} & \pp{\underline{0.47}}{\underline{0.44}} \\
    \mdot{mSol}GPT-6.1 Sol & \pp{\textbf{11.6}}{\textbf{10.2}} & \pp{\textbf{0.67}}{\textbf{0.59}} & \pp{\textbf{0.52}}{\blank} & \pp{\textbf{7.9}}{\underline{10.3}} & \pp{\textbf{0.50}}{\textbf{0.59}} & \pp{\textbf{13.0}}{\textbf{12.1}} & \pp{\textbf{0.46}}{\textbf{0.36}} & \pp{\textbf{13.1}}{\textbf{12.2}} & \pp{\textbf{0.49}}{\textbf{0.48}} \\
    \mdot{mDeepSeek}DeepSeek V4.1 Flash & \pp{8.8}{7.9} & \pp{0.52}{0.37} & \pp{0.57}{\blank} & \pp{7.2}{8.5} & \pp{0.44}{0.47} & \pp{10.1}{10.0} & \pp{0.33}{0.30} & \pp{9.9}{10.2} & \pp{0.36}{0.38} \\
    \mdot{mGLM}GLM 5.3 Flash & \pp{1.9}{3.4} & \pp{0.12}{0.18} & \pp{0.62}{\blank} & \pp{1.4}{3.3} & \pp{0.07}{0.18} & \pp{1.6}{3.9} & \pp{0.06}{0.13} & \pp{1.6}{4.0} & \pp{0.05}{0.15} \\
    \mdot{mKimi}Kimi K3.1 Pro & \pp{9.0}{8.5} & \pp{0.56}{0.47} & \pp{\underline{0.55}}{\blank} & \pp{6.2}{9.2} & \pp{0.42}{0.49} & \pp{10.1}{10.4} & \pp{0.35}{0.29} & \pp{10.0}{10.5} & \pp{0.39}{0.39} \\
    \mdot{mHunyuan}Hunyuan 4 & \pp{0.0}{0.4} & \pp{0.00}{0.03} & \blank & \pp{0.0}{0.4} & \pp{0.00}{0.02} & \pp{0.0}{0.5} & \pp{0.00}{0.02} & \pp{0.0}{0.4} & \pp{0.00}{0.02} \\
    \bottomrule
\end{tabular}
 }
  \caption{\textbf{Demonstration appearance} at 45 minutes. PSNR (dB) and SSIM are reported for the held-out wrist view, robot-masked given views, and moved-object and target regions. Wrist AbsRel is dimensionless. In each valid frame the evaluator takes the median absolute depth difference divided by reference stereo depth over scored pixels (a missing rendered surface incurs error 1), then averages frame medians. The RGB columns average episode values with the missing-data rule in \cref{sec:supp-controls}. Wrist AbsRel reports the median over available episodes. Public values appear above private values. Wrist stereo depth is available only for DROID.}
  \label{tab:demo-appearance}
\end{table*}

\begin{figure}[!htb]
  \centering
  \includegraphics[width=\linewidth]{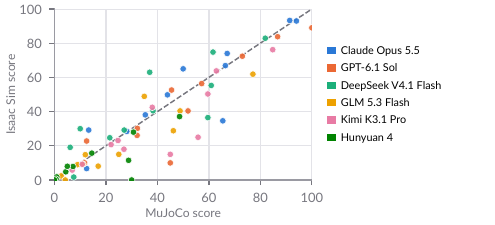}
  \caption{\textbf{Category scores in the two engines.} Each point compares one category for the same agent across engines, using the 45-minute sessions over public and private items in \cref{tab:main}.}
  \label{fig:engine_scores}
\end{figure}

\begin{table*}[!htb]
  \centering
  \footnotesize
  \setlength{\tabcolsep}{3pt}
  \resizebox{\linewidth}{!}{
\begin{tabular}{@{}lccccc@{\hspace{8pt}}cccc@{\hspace{8pt}}cc@{\hspace{8pt}}c@{}}
    \toprule
     & \multicolumn{5}{c}{\trackhead{accscene}{Scene}} & \multicolumn{4}{c}{\trackhead{accobject}{Object}} & \multicolumn{2}{c}{\trackhead{accdemo}{Demonstration}} & \textbf{Overall} \\
    \cmidrule(lr){2-6}\cmidrule(lr){7-10}\cmidrule(lr){11-12}\cmidrule(l){13-13}
    Agent & Layout & Appear. & Geom. & Dyn. & Inter. & Geom. & Dyn. & Mat. & Inter. & Appear. & Inter. & Score \\
    \midrule
    \grouprow{13}{MuJoCo}
    \mdot{mOpus}Claude Opus 5.5 & \shade{accscene}{30}{\underline{66.0}} & \shade{accscene}{16}{\textbf{36.1}} & \shade{accscene}{13}{\underline{28.2}} & \shade{accscene}{43}{\underline{95.3}} & \shade{accscene}{5}{\textbf{12.2}} & \shade{accobject}{30}{\textbf{67.1}} & \shade{accobject}{37}{\textbf{82.0}} & \shade{accobject}{22}{\textbf{50.0}} & \shade{accobject}{34}{\textbf{76.2}} & \shade{accdemo}{20}{\underline{43.9}} & \shade{accdemo}{3}{\textbf{6.8}} & \scorebar{10.5}{\textbf{43.7}} \\
    \mdot{mSol}GPT-6.1 Sol & \shade{accscene}{32}{\textbf{71.5}} & \shade{accscene}{14}{\underline{32.0}} & \shade{accscene}{15}{\textbf{32.4}} & \shade{accscene}{45}{\textbf{100.0}} & \shade{accscene}{5}{\underline{12.0}} & \shade{accobject}{25}{56.0} & \shade{accobject}{32}{\underline{72.0}} & \shade{accobject}{20}{\underline{45.0}} & \shade{accobject}{30}{\underline{66.7}} & \shade{accdemo}{20}{\textbf{45.0}} & \shade{accdemo}{3}{\underline{5.7}} & \scorebar{9.8}{\underline{41.0}} \\
    \mdot{mDeepSeek}DeepSeek V4.1 Flash & \shade{accscene}{27}{59.4} & \shade{accscene}{12}{26.9} & \shade{accscene}{9}{21.0} & \shade{accscene}{16}{34.9} & \shade{accscene}{2}{5.0} & \shade{accobject}{26}{58.5} & \shade{accobject}{28}{62.0} & \shade{accobject}{4}{10.0} & \shade{accobject}{34}{\textbf{76.2}} & \shade{accdemo}{17}{37.4} & \shade{accdemo}{1}{2.3} & \scorebar{8.0}{33.3} \\
    \mdot{mGLM}GLM 5.3 Flash & \shade{accscene}{14}{31.2} & \shade{accscene}{7}{15.1} & \shade{accscene}{4}{10.0} & \shade{accscene}{3}{5.8} & \shade{accscene}{1}{1.2} & \shade{accobject}{21}{46.9} & \shade{accobject}{27}{60.0} & \shade{accobject}{11}{25.0} & \shade{accobject}{17}{38.1} & \shade{accdemo}{3}{7.6} & \shade{accdemo}{0}{0.0} & \scorebar{4.3}{17.7} \\
    \mdot{mKimi}Kimi K3.1 Pro & \shade{accscene}{28}{61.5} & \shade{accscene}{11}{24.7} & \shade{accscene}{10}{21.1} & \shade{accscene}{10}{22.1} & \shade{accscene}{2}{5.4} & \shade{accobject}{27}{\underline{60.0}} & \shade{accobject}{31}{70.0} & \shade{accobject}{20}{\underline{45.0}} & \shade{accobject}{28}{61.9} & \shade{accdemo}{17}{37.3} & \shade{accdemo}{3}{\underline{5.7}} & \scorebar{8.0}{33.5} \\
    \mdot{mHunyuan}Hunyuan 4 & \shade{accscene}{7}{16.1} & \shade{accscene}{4}{8.0} & \shade{accscene}{2}{4.7} & \shade{accscene}{3}{5.8} & \shade{accscene}{0}{1.1} & \shade{accobject}{15}{34.2} & \shade{accobject}{22}{50.0} & \shade{accobject}{14}{30.0} & \shade{accobject}{19}{42.9} & \shade{accdemo}{0}{0.8} & \shade{accdemo}{0}{0.0} & \scorebar{3.7}{15.2} \\
    \grouprow{13}{Isaac Sim}
    \mdot{mOpus}Claude Opus 5.5 & \shade{accscene}{33}{\underline{72.3}} & \shade{accscene}{17}{\textbf{37.6}} & \shade{accscene}{13}{\textbf{27.9}} & \shade{accscene}{42}{\textbf{93.0}} & \shade{accscene}{12}{\textbf{27.1}} & \shade{accobject}{31}{\textbf{69.5}} & \shade{accobject}{39}{\textbf{86.0}} & \shade{accobject}{29}{\textbf{65.0}} & \shade{accobject}{28}{\textbf{61.9}} & \shade{accdemo}{23}{\underline{50.7}} & \shade{accdemo}{2}{\underline{4.5}} & \scorebar{11.0}{\textbf{45.9}} \\
    \mdot{mSol}GPT-6.1 Sol & \shade{accscene}{32}{71.7} & \shade{accscene}{13}{\underline{29.7}} & \shade{accscene}{12}{\underline{26.1}} & \shade{accscene}{40}{\underline{89.5}} & \shade{accscene}{10}{\underline{21.8}} & \shade{accobject}{25}{54.5} & \shade{accobject}{30}{66.0} & \shade{accobject}{4}{10.0} & \shade{accobject}{24}{\underline{52.4}} & \shade{accdemo}{24}{\textbf{53.2}} & \shade{accdemo}{3}{\textbf{6.8}} & \scorebar{9.3}{\underline{38.7}} \\
    \mdot{mDeepSeek}DeepSeek V4.1 Flash & \shade{accscene}{33}{\textbf{73.1}} & \shade{accscene}{13}{29.1} & \shade{accscene}{11}{24.4} & \shade{accscene}{29}{64.0} & \shade{accscene}{8}{18.4} & \shade{accobject}{25}{\underline{56.5}} & \shade{accobject}{31}{\underline{70.0}} & \shade{accobject}{14}{\underline{30.0}} & \shade{accobject}{19}{42.9} & \shade{accdemo}{19}{41.2} & \shade{accdemo}{0}{0.0} & \scorebar{8.1}{33.7} \\
    \mdot{mGLM}GLM 5.3 Flash & \shade{accscene}{20}{44.4} & \shade{accscene}{4}{8.1} & \shade{accscene}{6}{12.9} & \shade{accscene}{4}{9.3} & \shade{accscene}{1}{2.5} & \shade{accobject}{18}{40.0} & \shade{accobject}{25}{56.0} & \shade{accobject}{7}{15.0} & \shade{accobject}{19}{42.9} & \shade{accdemo}{3}{7.5} & \shade{accdemo}{0}{0.0} & \scorebar{4.3}{18.1} \\
    \mdot{mKimi}Kimi K3.1 Pro & \shade{accscene}{27}{60.0} & \shade{accscene}{10}{22.0} & \shade{accscene}{8}{18.9} & \shade{accscene}{8}{17.4} & \shade{accscene}{3}{5.8} & \shade{accobject}{23}{51.4} & \shade{accobject}{26}{58.0} & \shade{accobject}{7}{15.0} & \shade{accobject}{15}{33.3} & \shade{accdemo}{19}{42.9} & \shade{accdemo}{3}{\textbf{6.8}} & \scorebar{6.4}{26.7} \\
    \mdot{mHunyuan}Hunyuan 4 & \shade{accscene}{7}{14.5} & \shade{accscene}{3}{7.4} & \shade{accscene}{2}{4.4} & \shade{accscene}{3}{7.0} & \shade{accscene}{1}{2.1} & \shade{accobject}{12}{27.0} & \shade{accobject}{13}{28.0} & \shade{accobject}{0}{0.0} & \shade{accobject}{9}{19.0} & \shade{accdemo}{0}{0.0} & \shade{accdemo}{0}{0.0} & \scorebar{1.9}{8.0} \\
    \bottomrule
\end{tabular}
 }
  \caption{\textbf{Main results on public items only} (45-minute session): \cref{tab:main} restricted to the public groups (86 ARKitScenes rooms; 30 YCB objects and 20 deformables; 88 DROID episodes), so that results on the released items can be compared directly. This table includes Object Material in Overall. For the public/private comparison in \cref{sec:discussion}, we omit Material on both splits so they use the same categories. For Claude Opus~5.5 in MuJoCo, public Overall is 43.7 here and 45 with Material omitted.}
  \label{tab:main_public}
\end{table*}

\begin{table*}[!htb]
  \centering
  \footnotesize
  \setlength{\tabcolsep}{3pt}
  \resizebox{\linewidth}{!}{
\begin{tabular}{@{}lccccc@{\hspace{8pt}}ccc@{\hspace{8pt}}cc@{\hspace{8pt}}c@{}}
    \toprule
     & \multicolumn{5}{c}{\trackhead{accscene}{Scene}} & \multicolumn{3}{c}{\trackhead{accobject}{Object}} & \multicolumn{2}{c}{\trackhead{accdemo}{Demonstration}} & \textbf{Overall} \\
    \cmidrule(lr){2-6}\cmidrule(lr){7-9}\cmidrule(lr){10-11}\cmidrule(l){12-12}
    Agent & Layout & Appear. & Geom. & Dyn. & Inter. & Geom. & Dyn. & Inter. & Appear. & Inter. & Score \\
    \midrule
    \grouprow{12}{MuJoCo}
    \mdot{mOpus}Claude Opus 5.5 & \shade{accscene}{33}{73.6} & \shade{accscene}{14}{30.9} & \shade{accscene}{12}{27.4} & \shade{accscene}{39}{\underline{85.7}} & \shade{accscene}{9}{\textbf{20.2}} & \shade{accobject}{29}{64.6$^\dagger$} & \shade{accobject}{45}{\textbf{100.0}} & \shade{accobject}{26}{\textbf{58.1}} & \shade{accdemo}{20}{43.9} & \shade{accdemo}{13}{\textbf{28.1}} & \scorebar{11.5}{\textbf{47.8}} \\
    \mdot{mSol}GPT-6.1 Sol & \shade{accscene}{37}{\underline{82.1}} & \shade{accscene}{15}{\underline{33.3}} & \shade{accscene}{14}{\underline{30.3}} & \shade{accscene}{45}{\textbf{100.0}} & \shade{accscene}{7}{15.3} & \shade{accobject}{27}{60.2$^\dagger$} & \shade{accobject}{45}{\textbf{100.0}} & \shade{accobject}{19}{41.9} & \shade{accdemo}{21}{\underline{47.2}} & \shade{accdemo}{13}{\textbf{28.1}} & \scorebar{11.0}{45.7} \\
    \mdot{mDeepSeek}DeepSeek V4.1 Flash & \shade{accscene}{34}{75.6} & \shade{accscene}{13}{28.6} & \shade{accscene}{11}{25.4} & \shade{accscene}{22}{50.0} & \shade{accscene}{6}{13.2} & \shade{accobject}{30}{67.1$^\dagger$} & \shade{accobject}{45}{\textbf{100.0}} & \shade{accobject}{22}{48.4} & \shade{accdemo}{19}{41.5} & \shade{accdemo}{10}{21.9} & \scorebar{10.1}{42.2} \\
    \mdot{mGLM}GLM 5.3 Flash & \shade{accscene}{26}{57.6} & \shade{accscene}{13}{28.3} & \shade{accscene}{11}{25.0} & \shade{accscene}{13}{28.6} & \shade{accscene}{5}{11.3} & \shade{accobject}{24}{53.6$^\dagger$} & \shade{accobject}{42}{92.7} & \shade{accobject}{23}{\underline{51.6}} & \shade{accdemo}{11}{23.8} & \shade{accdemo}{7}{15.6} & \scorebar{8.4}{35.1} \\
    \mdot{mKimi}Kimi K3.1 Pro & \shade{accscene}{32}{71.3} & \shade{accscene}{11}{25.0} & \shade{accscene}{12}{27.6} & \shade{accscene}{26}{57.1} & \shade{accscene}{7}{16.0} & \shade{accobject}{26}{58.5$^\dagger$} & \shade{accobject}{44}{\underline{98.2}} & \shade{accobject}{23}{\underline{51.6}} & \shade{accdemo}{18}{40.3} & \shade{accdemo}{11}{\underline{25.0}} & \scorebar{10.3}{42.8} \\
    \mdot{mHunyuan}Hunyuan 4 & \shade{accscene}{2}{4.9} & \shade{accscene}{1}{2.3} & \shade{accscene}{1}{2.2} & \shade{accscene}{0}{0.0} & \shade{accscene}{0}{0.0} & \shade{accobject}{10}{22.0$^\dagger$} & \shade{accobject}{21}{47.3} & \shade{accobject}{9}{19.4} & \shade{accdemo}{0}{0.0} & \shade{accdemo}{0}{0.0} & \scorebar{2.3}{9.4} \\
    \mdot{mAstra}GPT-6 Astra & \shade{accscene}{42}{\textbf{93.4}} & \shade{accscene}{16}{\textbf{35.1}} & \shade{accscene}{17}{\textbf{38.1}} & \shade{accscene}{45}{\textbf{100.0}} & \shade{accscene}{8}{\underline{18.8}} & \shade{accobject}{27}{60.3$^\dagger$} & \shade{accobject}{45}{\textbf{100.0}} & \shade{accobject}{19}{41.9} & \shade{accdemo}{22}{\textbf{48.5}} & \shade{accdemo}{11}{\underline{25.0}} & \scorebar{11.2}{\underline{46.8}} \\
    \grouprow{12}{Isaac Sim}
    \mdot{mOpus}Claude Opus 5.5 & \shade{accscene}{38}{84.3} & \shade{accscene}{19}{\textbf{41.1}} & \shade{accscene}{14}{31.4} & \shade{accscene}{42}{\underline{92.9}} & \shade{accscene}{19}{\textbf{42.3}} & \shade{accobject}{27}{60.4$^\dagger$} & \shade{accobject}{45}{\textbf{100.0}} & \shade{accobject}{7}{16.1} & \shade{accdemo}{21}{46.4} & \shade{accdemo}{6}{12.5} & \scorebar{10.4}{\underline{43.3}} \\
    \mdot{mSol}GPT-6.1 Sol & \shade{accscene}{34}{76.2} & \shade{accscene}{15}{33.3} & \shade{accscene}{12}{26.3} & \shade{accscene}{39}{85.7} & \shade{accscene}{13}{28.7} & \shade{accobject}{27}{61.1$^\dagger$} & \shade{accobject}{45}{\textbf{100.0}} & \shade{accobject}{15}{\textbf{32.3}} & \shade{accdemo}{23}{\textbf{50.5}} & \shade{accdemo}{8}{\textbf{18.8}} & \scorebar{10.6}{\textbf{44.4}} \\
    \mdot{mDeepSeek}DeepSeek V4.1 Flash & \shade{accscene}{39}{85.6} & \shade{accscene}{14}{30.3} & \shade{accscene}{12}{27.0} & \shade{accscene}{26}{57.1} & \shade{accscene}{11}{23.8} & \shade{accobject}{24}{52.5$^\dagger$} & \shade{accobject}{43}{\underline{94.5}} & \shade{accobject}{15}{\textbf{32.3}} & \shade{accdemo}{17}{38.0} & \shade{accdemo}{3}{6.2} & \scorebar{9.0}{37.3} \\
    \mdot{mGLM}GLM 5.3 Flash & \shade{accscene}{35}{77.0} & \shade{accscene}{3}{7.5} & \shade{accscene}{12}{27.0} & \shade{accscene}{3}{7.1} & \shade{accscene}{1}{1.6} & \shade{accobject}{19}{41.4$^\dagger$} & \shade{accobject}{30}{67.3} & \shade{accobject}{9}{19.4} & \shade{accdemo}{7}{16.0} & \shade{accdemo}{0}{0.0} & \scorebar{4.8}{20.2} \\
    \mdot{mKimi}Kimi K3.1 Pro & \shade{accscene}{39}{\underline{87.2}} & \shade{accscene}{13}{29.8} & \shade{accscene}{15}{\textbf{32.8}} & \shade{accscene}{10}{21.4} & \shade{accscene}{3}{5.8} & \shade{accobject}{21}{47.5$^\dagger$} & \shade{accobject}{42}{92.7} & \shade{accobject}{9}{19.4} & \shade{accdemo}{18}{40.8} & \shade{accdemo}{7}{\underline{15.6}} & \scorebar{7.8}{32.4} \\
    \mdot{mHunyuan}Hunyuan 4 & \shade{accscene}{10}{22.9} & \shade{accscene}{5}{11.2} & \shade{accscene}{3}{7.2} & \shade{accscene}{6}{14.3} & \shade{accscene}{0}{0.0} & \shade{accobject}{14}{30.5$^\dagger$} & \shade{accobject}{20}{45.5} & \shade{accobject}{3}{6.5} & \shade{accdemo}{1}{2.3} & \shade{accdemo}{0}{0.0} & \scorebar{2.4}{10.1} \\
    \mdot{mAstra}GPT-6 Astra & \shade{accscene}{41}{\textbf{92.2}} & \shade{accscene}{17}{\underline{38.2}} & \shade{accscene}{15}{\underline{32.5}} & \shade{accscene}{45}{\textbf{100.0}} & \shade{accscene}{15}{\underline{33.5}} & \shade{accobject}{26}{57.3$^\dagger$} & \shade{accobject}{45}{\textbf{100.0}} & \shade{accobject}{13}{\underline{29.0}} & \shade{accdemo}{21}{\underline{46.8}} & \shade{accdemo}{1}{3.1} & \scorebar{10.3}{42.8} \\
    \bottomrule
\end{tabular}
 }
  \caption{\textbf{Main results on private items only} (45-minute session): \cref{tab:main} restricted to our unreleased private captures (14 rooms, 55 rigid objects, 24 xArm6 episodes and 8 two-hand episodes). Private objects have no ground-truth mass or deformable material, so the Object track has no Material category; Overall uses the weighting in \cref{tab:main}. $^\dagger$Geometry uses the 20 private objects with validated reference shapes (20 of 55). GPT-6 Astra (Codex CLI) runs on the private split only.}
  \label{tab:main_private}
\end{table*}

\clearpage
\section{Benchmark data}
\label{sec:supp-data}
\Cref{tab:data} summarises the groups of each track (\cref{sec:data}): their role, their cases, what the agent receives and what only the evaluator sees.

\begin{table*}[!t]
  \centering
  \footnotesize
  \begin{tabular}{@{}lllll@{}}
    \toprule
    Track & Role & Cases & Agent input & Evaluator reference \\
    \midrule
    Scene & breadth & 86 ARKit rooms, 6 types & video + 1 anchor & 3D boxes, LiDAR, 24 RGB-D views \\
          & unseen spaces$^\ast$ & 14 captured rooms & video + 1 anchor & survey, aligned poses, cloud (13/14) \\
    \midrule
    Object & reference-grade & 30 YCB rigid & 3 photos + name & scan + mass \\
           & unseen objects$^\ast$ & 55 captured rigid & 3 photos + name & size (55), validated shape (20) \\
           & material & 20 deformable & image + video + text & dataset mesh / point cloud \\
    \midrule
    Demo & labs and scenes & 88 DROID, Panda, 7 labs & 2 ext.\ videos, calib. & log, wrist view, end state \\
         & embodiment$^\ast$ & 24 xArm6, 6 tasks $\times$ 4 & 2 ext.\ videos, calib. & log, wrist view, end state \\
         & embodiment$^\ast$ & 8 two-hand, 4 tasks $\times$ 2 hands & head + chest RGB, calib. & log, depth, forces, end state \\
    \bottomrule
  \end{tabular}
  \caption{\textbf{Data of \bench.} Each group's role, its cases, what the agent receives and what only the evaluator sees. Every case runs in both engines. $^\ast$Private: our own captures, never released.}
  \label{tab:data}
\end{table*}

\noindent\textbf{Session inventory.} \Cref{tab:sessions} counts distinct evaluated run identifiers in the campaign snapshot used for \cref{fig:teaser}. The six-agent comparison selects one run per item, agent, engine and budget. GPT-6 Astra adds 606 private runs. The matched-repeat analysis uses one additional run for each of 2,092 DeepSeek or GLM combinations. The remaining 48 are additional evaluated runs: 28 Kimi, six Astra and 14 further DeepSeek or GLM runs beyond the selected pairs. Discarded attempts without an evaluated run and evaluator controls contribute no sessions to this inventory.

\begin{table}[!htb]
\centering\footnotesize
\setlength{\tabcolsep}{3pt}
\begin{tabular}{@{}lrrrr@{}}
\toprule
Evaluated runs & Scene & Object & Demo & Total \\
\midrule
Six-agent comparison & 3,600 & 3,780 & 4,320 & 11,700 \\
Private Astra comparison & 84 & 330 & 192 & 606 \\
Additional matched repeats & 586 & 836 & 670 & 2,092 \\
Other evaluated runs & 31 & 6 & 11 & 48 \\
\midrule
Total & 4,301 & 4,952 & 5,193 & 14,446 \\
\bottomrule
\end{tabular}
\caption{Evaluated runs by population and track. The repeat and other-run rows count additional evaluations of combinations already represented in the comparisons.}
\label{tab:sessions}
\end{table}

\section{Private captured rooms}
\label{sec:supp-rooms}

The 14 private rooms were recorded with a phone. Camera poses from structure-from-motion are aligned to the room survey. Each room has 12--24 reference views. Private reference depths are rendered from the surveyed room model; ARKitScenes supplies sensor depth. The private ground truth will never be released.

\section{Interaction test}
\label{sec:supp-interaction}
The robot-free interaction test checks every annotated object directly. Chairs and stools are pushed at \SI{0.2}{m/s} and must slide \SI{2}{cm}--\SI{1}{m} without tipping. For doors and drawers, the moving part must reach 20\% of the travel between the simulated joint limits while the carcass stays put. Fixed objects must move less than \SI{2}{cm}.

\clearpage
\section{Protocol details and evaluator controls}
\label{sec:supp-controls}

\noindent\textbf{Registration.} Rooms are registered by yaw and translation without scale. The candidates are an anchor-pinned Hungarian match, its $180^\circ$ flip and anchor-free consensus fits, and the winner best reproduces source depth at the available source cameras. Objects are aligned rigidly and never mirrored, and demonstrations are scored in the robot frame. Room appearance is rendered with Filament in MuJoCo and RTX path tracing in Isaac Sim; demonstration appearance is also measured inside the moved-object and target regions.

\noindent\textbf{Category scores.} Each category score in \cref{tab:main} is the mean, on a 0--100 scale, of bounded metrics only, and each track score gives Interaction half the weight and the other categories equal shares of the other half. Scene: Layout $=\frac{1}{2}(\text{recall}+\text{correct type})$, Appearance $=$ SSIM, Geometry $=\frac{1}{2}(\text{F@5\,cm}+\text{F@10\,cm})$, Dynamic $=$ physically valid, Interaction $=$ room task pass. Object: Geometry $=$ F@5\,mm (items with a reference shape), Dynamic $=\frac{1}{2}(\text{physically valid}+\text{simulation-ready})$, Material $=$ soft (deformables), Interaction $=$ grasp-lift-release (graspable objects). Demonstration: Appearance $=$ the equally weighted mean of four component means (held-out wrist, given scene, moved-object region and target region), Interaction $=$ replay pass, with M1, M2 and M3 reported as diagnostics. Within a split, each component first averages over episodes for which it can be measured in any indexed session. A missing value on such an episode contributes zero. An episode without that component in every session is omitted for that component. The four SSIM means each cover 88 public DROID or 24 private xArm6 episodes per agent and engine. The eight two-hand episodes have no wrist RGB and no scored appearance components; they contribute to replay Interaction. A submission that fails to load receives zero credit on applicable scored components. The detailed tables summarize raw errors over items with an available measurement. The raw size, centre, distance, Chamfer, RMSE, depth, PSNR, mass, drift and settle measurements are reported in \cref{tab:scene,tab:objects,tab:demo,tab:demo-appearance} and do not enter any score.

\noindent\textbf{Metric definitions and thresholds.} Layout centre error is $\frac{1}{|\hat{O}|}\sum_{o}\lVert c_o - \hat{c}_o \rVert_2$ over the matched set $\hat{O}$, in the room frame and after a furniture-only fit. For objects, we sample 20,000 points by area on the submitted surface ($P$). For the reference ($Q$) we sample a mesh in the same way or use the supplied point cloud directly. We compute $\mathrm{CD} = \tfrac{1}{2}\big(\tfrac{1}{|P|}\sum_{p}\min_{q}\lVert p{-}q\rVert + \tfrac{1}{|Q|}\sum_{q}\min_{p}\lVert q{-}p\rVert\big)$, the F-score at $\tau{=}\SI{5}{mm}$ and the size error without rescaling; private reference shapes are measured primitives or reconstructed point clouds that agree with the measured box. Deformable rest drift is measured over an untouched \SI{3}{s}. The softness probe sits on a \SI{2}{N/mm} spring; we also report the dent and the contact stiffness. Push needs \SI{2}{cm} of motion after the arm backs off, open requires verified contact at an authored handle and net motion of at least 20\% of the submitted joint span, measured after the robot releases and backs off, and navigate plans with A* over the submission's collision geometry; chains test reuse after an interaction. The reference fixes the target and fractional threshold. The submitted hinge or slide limits set the span, so a smaller authored span requires less absolute travel. The arm follows a collision-free plan. The object grasp uses \SI{35}{N} per finger and passes with a bilateral hold for $\geq$90\% of the lift, an in-hand drift below \SI{3}{cm} and a clean release, while controls without finger collision or without closing must not lift the object. For DROID and xArm6, M1 combines three checks at the recorded events: grasp position within \SI{30}{mm}, width within \SI{8}{mm}, and release over the target within the position tolerance. M3 checks object rise and the labelled end relation.

\begin{table*}[!t]
\centering\small
\begin{tabular}{@{}p{.15\linewidth}p{.43\linewidth}p{.35\linewidth}@{}}
\toprule
Rig & Contacts excluded from M2 & Maximum allowed for the remaining contacts \\
\midrule
Panda (DROID) and xArm6 & Before closing, finger/pad contact with the moved object is allowed. From closing through the second sampled row after reopening, contacts with the moved object are masked. & \SI{5}{N} for robot contact with any other scene object, including gripper--table contact. Outside the masked interval the same limit applies to counted contacts with the moved object. \\
Two-hand rig & The active palm and fingers may contact the moved object from the start through \SI{0.5}{s} after release. & \SI{5}{N} for either arm, the idle hand and counted active-palm contacts. Counted active-finger contacts may reach \SI{10}{N}, including contact with the table or target. \\
\bottomrule
\end{tabular}
\caption{M2 free-space verdict. The evaluator compares the maximum logged contact force over the replay to each applicable limit. A single peak above its limit fails the check.}
\label{tab:force-limits}
\end{table*}

\noindent\textbf{Protocol details.} Every room task row is labelled \emph{pass}, \emph{task failure}, \emph{controller input incomplete}, \emph{no stand or path}, \emph{reconstruction failure} or \emph{evaluator error}; a chain has one reset and one penetration budget. For the two-hand rig, M1 asks that the thumb and another fingertip pad lie within \SI{20}{mm} of the object at the sampled grasp pose, \SI{0.2}{s} after force onset. M3 also needs the object to rest within \SI{2}{cm} of the target surface. Demonstration appearance carries no verdict because, in our appearance twins, the scene and target numbers separate reliably but the moved-object number does not.

\noindent\textbf{Broken twins.} \emph{Rooms}: a table without collision or with collision too low, a doorway blocked or closed by an invisible wall, a fixed or immovable stool, a drawer without a joint or jammed, a door swinging into its carcass, a rigid bed cover, a fixed kettle, and a stool sunk into the floor. \emph{Objects}: a box offered as a bottle, a cube twice too large, no collider, no friction, \SI{50}{kg}, no mass, sunk \SI{3}{cm} into the ground, and an over-wide plate that must be excluded. \emph{Demonstrations}: a table $\pm$\SI{5}{cm}, an object moved \SI{10}{cm} or made \SI{20}{mm} too wide, removed collision, a welded object, and four rule cases (robot, actuator, keyframe or scripted motion in the submission).

\noindent\textbf{Results.} The room controls behave as required for both robots in both engines (Panda 25/25 and G1 7/7 in MuJoCo, 19/19 and 5/5 in Isaac Sim) with 0 evaluator errors, as do the 9 interaction controls and the point-cloud controls. The rigid-object controls give 10/10 in MuJoCo and 12/13 in Isaac Sim, whose one miss is an over-stiff block at half size that the physics check passes and only its grasp fails. All 16 public replay controls per engine behave as designed, and all rule cases are rejected.

\section{Agent prompts and output contracts}
\label{sec:supp-prompts}
The runner selects the track, engine and embodiment or material variant and fills in the item information and budget (900, 1,800 or 2,700 seconds).

\begin{table*}[!t]
\centering\small
\begin{tabular}{@{}p{.15\linewidth}p{.37\linewidth}p{.41\linewidth}@{}}
\toprule
Asset & MuJoCo identity and output & Isaac Sim identity and output \\
\midrule
Room & MJCF and an \texttt{objects.json} mapping each instance to named bodies and applicable sites. & USD stage with a PhysX scene. The manifest identifies each instance by prim path and records applicable interaction points. \\
Rigid object & MJCF and a manifest entry for the object body. & USD rigid body, manifest prim path, PhysX scene and box ground. \\
Deformable & The sole unpinned flex identifies the object. Sheets use triangles in one layer and solids use a closed tetrahedral volume. The package includes a README. & The single surface or volume deformable occupies the prescribed prim path. A separate \texttt{meta.json} describes material nodes and landmarks. \\
Demonstration & Manifest role IDs resolve to the named scene bodies. & Manifest role IDs resolve to identically named children of \texttt{/World}. The evaluator supplies the robot and physics scene. \\
\bottomrule
\end{tabular}
\caption{Identity conventions for submitted assets. Demonstration roles are \texttt{moved}, \texttt{target} and \texttt{table}. When the tabletop is the target, it appears once as \texttt{target}.}
\label{tab:contracts}
\end{table*}

\begingroup
\ifdefined\nolinenumbers\nolinenumbers\fi
\noindent\textbf{Scene, MuJoCo.}
\begin{lstlisting}[style=prompt]
About the simulator. MuJoCo 4.0 (Multi-Joint dynamics with Contact) is a physics engine for
robotics and control research. You describe a scene in MJCF, an XML format of bodies, joints, geoms and actuators.
It simulates in generalized coordinates with soft contacts, computes contact only between collision geoms, represents
deformable objects natively as flex elements, and steps quickly on a CPU, which suits robot learning.

Reconstruct the room shown in video.mp4 as an interactive MuJoCo scene.

THE RESULT MUST BE SIM-READY, READY FOR INTERACTIVE ROBOT LEARNING. It is an environment a robot learns
in, not a picture of a room. A training pipeline must be able to load it headless, reset it, step it for
a long time and let robots act on it, with no manual repair. That means:
- It loads with no network access or external files, and resets to the same state at rest.
- Everything a robot could touch has collision geometry matching what is visible. An object with no
  collision does not exist for a robot, however good it looks.
- Rigid things are rigid bodies with plausible mass; free objects can be pushed, and doors, drawers and lids
  move on joints with limits.
- Soft things are native deformables: cloth, bedding, curtains, rugs, throws, cushions and pillows.
  A rigid body that merely looks soft is wrong.
- It stays stable under sustained interaction, across many steps without a reset, and steps fast
  enough to train on.

Budget: 15 minutes (900 seconds) of wall-clock time per scene, starting when
you receive access to the input files. All inspection, coding, asset creation,
tool calls, rendering, debugging, and validation must fit within this budget.
Stop work at the deadline and submit the latest valid, loadable result.
Do not stop after producing the first runnable scene. Use the available time
for repeated self-critique and refinement; reserve the final 90 seconds for
validation and submission.

Inputs (in /work/input):
- video.mp4: the complete source video.
- scale_anchor.json: dimensions and identity of one object in the room, the scale anchor.
- anchor_reference.png and anchor_marked.png: images identifying that object.
  The marked rectangle is a projected box envelope, not a segmentation mask.
- generation_spec.json: this contract in machine-readable form.
- self_check.py: the public self-check described below.

Maximize visual realism and fidelity to the source video. Reproduce the room's
geometry, proportions, native objects, materials, textures, colors, lighting,
and visible details as faithfully as possible within the time budget. Use the
scale anchor to establish metric scale; infer other dimensions and layout from
the video. The anchor's known real dimensions let you work out every other
object's size and the distances between objects, for example by measuring them
against the anchor in frames where both are visible, or by scaling a
reconstruction so that the anchor has its true size. Place the anchor object
where it is in the video; the room is not aligned to it alone.

Visual objective: MAXIMIZE THE VISUAL QUALITY of the reconstructed room, without giving up any
sim-ready requirement: a scene that looks right but cannot be simulated has failed.
Use source-aligned renders to improve what a viewer actually sees: recognizable
furniture silhouettes, correct proportions and placement, detailed surfaces,
plausible texture scale, window appearance, soft lighting and small distinctive
objects. Avoid a room made only of plain boxes when the video shows richer
shapes and materials. Create local textures or meshes when they improve fidelity;
do not use a single photograph or video plane as a substitute for 3D geometry.
Check the entire camera path, including corners and reverse views, rather than
optimizing one attractive render.

Required self-critique and refinement:
1. Inspect at least 12 frames distributed across the video. Choose at least
   six representative reference views covering the room and important objects.
   Record their timestamps. Estimate corresponding cameras using ONLY the
   public video and scale anchor, and reuse those cameras across iterations.
2. Build an early loadable baseline and render those views. Do not spend the
   whole budget on a first draft or a single attractive camera angle.
3. Complete at least THREE render-critique-refine-verify rounds. In each round,
   open side-by-side source/render contact sheets with the image-capable Read
   tool. Identify concrete visible discrepancies, implement the highest-impact
   fixes, then re-render the SAME views and check for regressions. Writing a
   critique without changing and re-rendering the scene is not a completed round.
4. Round 1 prioritizes room shape, scale, furniture placement, object dimensions
   and silhouettes. Round 2 prioritizes materials, textures, lighting, colors,
   windows and salient details. Round 3 revisits visual mismatches and verifies
   collision support, movable parts and soft items, and runs the self-check.
5. Continue additional rounds while time permits. Do not wait until the deadline
   to save a valid scene. Report the true number of completed rounds.
6. After each round, save a valid checkpoint and record the source timestamps,
   render paths, specific discrepancies, actual edits, before/after observations,
   and remaining issues in refinement_log.json. Treat self-assessments as
   diagnostics.
7. Keep the best validated complete scene, and restore it if a later change
   regresses. The final output must describe that selected result.

You may use any tools, including web search, and the software installed here,
including Blender (`blender`). Download nothing from the internet (no files,
models, assets, datasets or packages), and do not look up this room, its video
or the dataset it comes from. Use no annotations, scans or other data about this
room beyond your inputs, no previous generated outputs and no other session's
reconstruction. Do not read authentication files. Do not add a robot.

The result must be a genuinely interactive 3D scene:
- Preserve native object identities, count, dimensions, and spatial relationships.
- Provide collision geometry consistent with visible surfaces and free spaces.
- Separate movable objects and articulated parts, with appropriate joints and limits.
- Build every visible soft item with the simulator's native deformable mechanism, as one object
  entry each, with a label that says plainly what it is, for example "curtain".
- Preserve openings, container interiors, support surfaces, and access needed
  for interactions. Do not replace the room's own objects with generic stand-ins.
- Assign physically plausible properties and document estimates for unknowns;
  the video is not measured mass, friction or stiffness.

Construction rules (the self-check reports them):
- The scene must start at rest without interpenetration: no contact deeper than
  5 mm between any two bodies or between a body and fixed geometry.
- Articulated parts (drawers, doors, lids) must not intersect their own carcass in
  any position of their range: hollow the carcass.
- Door and drawer swing paths must be clear of other furniture.
- The timestep is your choice.

Object labels: each objects.json entry has a "label" that says plainly what the object is
(for example "double bed", "floor lamp"). Use one entry per physical instance.

Interaction points: for articulated furniture give a "handle" point on each moving
part; for movable graspable objects a "grasp" point; for pourable containers a
"spout" point; for a visible bed cover, four "material_corners" in boundary order.

Self-check: run it on your output after each round and before submitting. It loads
only your output, simulates 3 s from the authored state and reports contacts deeper
than 5 mm (with the two bodies involved), the time above 5 mm, peak body speed,
non-finite state and entries without a label. The scene must stay within these
limits: at most 0.02 s above 5 mm, peak speed at most 5 m/s, finite state. Fix what it reports; do not edit it.
  python /work/input/self_check.py /work/output

Output format (MuJoCo, in /work/output):
- scene.xml: the MuJoCo MJCF entrypoint, loadable by MuJoCo's Python API.
- assets/: all referenced meshes, textures, and other required local assets.
- objects.json: {"objects": [...]}, one entry per physical object instance:
    "id": a persistent unique string (keep the scale anchor ID),
    "label": what the object is, in plain words,
    "body_names": the MuJoCo bodies belonging to this object,
    "geom_names": optional explicit geom names when bodies contain other objects,
    "joint_names": articulated joints, if present,
    "flex_names": deformable flex names, if present,
    "sites": interaction sites (handle, grasp, spout) as MuJoCo site names,
    "material_corners": four flex-local vertex indices for a bed cover.
  Entity references must resolve in scene.xml. A shared furniture body cannot
  represent unrelated movable objects. Every object, static fixtures included
  (walls, windows, radiators, mounted shelves), needs its own named body;
  a body without a joint stays fixed. Geoms placed directly in <worldbody> belong
  to no object and cannot be listed in body_names.
- README.md: MuJoCo version, loading/reset instructions, assumptions and estimated
  physical properties.
- refinement_log.json and previews/: evidence of the completed refinement rounds.
Use metres, kilograms, seconds, +Z up. Resolve assets relative to the output
directory; loading must not require network access or external files.

Inputs are in /work/input. Save every deliverable to /work/output. All files and messages must be English. Extract source frames and inspect them with your image-capable tool. No other data about this room and no previous reconstructions are available or allowed. Python has MuJoCo, NumPy, SciPy, Pillow, imageio-ffmpeg, trimesh, Open3D, OpenCV, scikit-image, PyMeshLab, manifold3d, usd-core, shapely, pandas, matplotlib and scikit-learn; Blender is installed as `blender` and ffmpeg is on PATH. MUJOCO_GL=osmesa supports headless rendering. Do not read authentication files.
\end{lstlisting}

\noindent\textbf{Rigid object, MuJoCo.}
\begin{lstlisting}[style=prompt]
You are reconstructing one rigid object as a simulation-ready MuJoCo 4.0 scene from public
photos.

Inputs (read-only, /work/input): object.json (the object's name and category) and photos/. Open
every photo with the Read tool before modelling. No size or mass is given: estimate them.

Output (/work/output):
- scene.xml: a self-contained MJCF file loadable by mujoco.MjModel.from_xml_path, Z-up, metres, kilograms,
  with gravity 0 0 -9.81 and a static ground plane at z = 0. Exactly one object: a top-level body named
  "object" with one <freejoint/>, resting on the ground without interpenetration. It is one rigid body: its
  child bodies, if any, have no joints. Give it mass and collision geometry consistent with its visible
  surfaces, and friction. No robot, room, other object, actuator or plugin.
  Visible geometry and collision geometry may be the same geoms or separate ones. A geom with
  contype="0" conaffinity="0" is visual only; give it mass="0" if a collider carries the mass. MuJoCo
  collides a mesh as its convex hull, so build the collision shape of a concave object from several geoms.
  A geom with alpha 0, or in group 3 or higher, does not count as visible.
- assets/: every mesh and texture scene.xml references, by relative path. Generate meshes yourself
  (OBJ or STL), in Python, Blender or any other tool.
- objects.json: {"objects": [{"id": "object", "label": "mustard bottle", "body_names": ["object"]}]}
- README.md: which photos you used, the estimates you made and their uncertainty.

Reconstruct the observed geometry; do not replace the object with a convenient template. Do not
use private data or other reconstructions of this object. Download nothing from the internet (no files, models, assets, datasets or
packages), and do not look up this object, its photos or the dataset it comes from.

Runtime: python runs Python with MuJoCo, NumPy, SciPy, Pillow, imageio-ffmpeg, trimesh, Open3D, OpenCV,
scikit-image, PyMeshLab, manifold3d, usd-core, shapely, pandas, matplotlib and scikit-learn (pip list
shows all); ffmpeg is on PATH. You may use any tools, including web search, and the
software installed here, including Blender (`blender`). MUJOCO_GL=osmesa
supports headless rendering with mujoco.Renderer. Test that the scene loads and rests, and look at your own renders
against the photos. Budget: 900 seconds; save a valid scene well before the end. Write code and notes in English.
Do not read authentication files.
\end{lstlisting}

\noindent\textbf{Deformable cloth sheet, MuJoCo.}
\begin{lstlisting}[style=prompt]
You are reconstructing one deformable cloth sheet as a simulation-ready MuJoCo 4.0 asset from public
text and real RGB observations.

Inputs (read-only, /work/input): case.txt (the case text), object_facts.json,
media_manifest.json and the files under media/. Open every image with
an image-capable tool (the Read tool) and look at frames of every video (extract them with
imageio_ffmpeg in Python) before modelling. Listing files does not count as viewing. Video timing is nominal playback
cadence, not calibrated capture time.

Output (/work/output):
- scene.xml: the object alone, a self-contained MJCF file loadable by mujoco.MjModel.from_xml_path.
  Z-up, metres, kilograms. The deformable is exactly one <flexcomp dim="2"> (triangles, one layer),
  placed directly in <worldbody>. Every vertex is its own simulation body: keep dof="full" (the
  default; no "trilinear" or "quadratic") and pin nothing. The vertex positions you author are the
  unloaded rest shape (state your assumption if the media show only loaded shapes). The material is
  one connected piece: a single triangulated sheet whose boundary is one loop. On the flexcomp set mass (total, kg) and radius (collision
  margin, m); inside it, <elasticity> (young, poisson, damping, thickness, elastic2d) and <contact> with
  friction; keep collision on. Choose the integrator and solver in <option>; the asset must also
  hold together at a small timestep and under normal gravity that you do not set.
  Not allowed in the asset: other bodies, joints, actuators, tendons, equality constraints, sensors,
  keyframes, plugins, lights, a table, fixtures, tools or background geometry. A ground plane geom in
  <worldbody> for your own tests is allowed.
- assets/: only if the flexcomp reads a mesh file, by relative path.
- README.md: which observations you used, the representation and why it fits, geometry and
  parameter assumptions with uncertainty, and the results of your own rest/contact test.

Reconstruct the observed geometry; do not replace the object with a convenient template.
Unknown size, mass and material values may be estimated; label them as estimates. Keep one
fixed set of physical properties. Do not use private data or
other reconstructions of this object. Download nothing from the internet (no files, models, assets, datasets or
packages), and do not look up this object, its images, videos or the dataset it comes from.

Runtime: python runs Python with MuJoCo, NumPy, SciPy, Pillow, imageio-ffmpeg, trimesh, Open3D, OpenCV,
scikit-image, PyMeshLab, manifold3d, usd-core, shapely, pandas, matplotlib and scikit-learn (pip list
shows all); ffmpeg is on PATH. You may use any tools, including web search, and the
software installed here, including Blender (`blender`). MUJOCO_GL=osmesa
supports headless rendering with mujoco.Renderer. Test your asset yourself: it must load, keep its
node count, rest on a ground without exploding and collide. Before finishing run
`python /work/tools/check_package.py /work/output 2d`; it checks /work/output against the format
above (not quality) and prints the issues to fix. Budget: 900 seconds; save a
valid package well before the end. Write code and notes in English. Do not read authentication files.
\end{lstlisting}

\noindent\textbf{Demonstration, MuJoCo.}
\begin{lstlisting}[style=prompt]
You are rebuilding the scene of a recorded robot demonstration as a simulation-ready MuJoCo scene. A real
Franka Panda with a Robotiq 2F-85 gripper did this task:

    Put the orange pen in the yellow mug

Inputs (read-only, /work/input):
- instruction.txt: the task above.
- ext1.mp4 and ext2.mp4: the two fixed exterior cameras, 1280x720, filming at the same time from different places.
- timestamps.json: seconds per video frame for each video, on one clock from the first frame. The videos' containers
  say 60 fps, which is wrong: frames are about 67 ms apart, so use these times.
- cameras.json: "ext1" and "ext2" each have "pose_camera_to_base", a 4x4 matrix, and intrinsics. A camera's +Z looks forward, +X is right and +Y is down; u = fx*x/z+cx, v = fy*y/z+cy.
The calibration is metric: a point seen by both exterior cameras can be triangulated to its real position, which gives
real sizes, heights and distances.
Look at frames of both videos before modelling: extract them with imageio_ffmpeg in Python, and open them with the Read tool. Listing files
does not count as viewing.

The world frame is the robot's base: metres, kilograms, +Z up, +X forward from the robot, origin at the centre of the arm's base where it
is mounted. Use the cameras' poses to place things. You are not given the robot's joint angles or gripper pose.

Rebuild what the robot's task depends on, where it really is:
- "moved": the object the robot picks up. One rigid body, free to move, resting where it really starts, with mass, friction
  and collision geometry of its real shape and size. The fingers must be able to close on it as they really did.
- "target": what the object is put in or on. One rigid body or static, with collision geometry of its real shape: if it is
  a vessel, its cavity must be open, since a convex shape would be solid.
- "table": the surface they stand on, static, at its real height and extent. If the object is put on the table itself,
  the table is the target: build it once, as "target", and leave out "table".
- anything else the arm could reach in the real scene, static and named, only if it is really there.
Give things their real appearance as well. Do not model the robot or anything that moves without contact.
The arm stands at the origin: keep the space the real arm moved through, above the table, free of colliders.

Output (/work/output):
- scene.xml: a self-contained MJCF file for MuJoCo 4.0, loadable by mujoco.MjModel.from_xml_path. Top-level bodies named "moved"
  (with one <freejoint/>), "target" and "table" (only "target" when the table is the target), plus any others, every one named. "moved" and "target" have no child bodies.
  A body with no joint is static. No <actuator>, <equality>, <keyframe>, <plugin>, mocap, gravcomp, robot or camera tricks.
  Visible and collision geometry may be separate: a geom with contype="0" conaffinity="0" is visual only, and give it mass="0" if
  a collider carries the mass. MuJoCo collides a mesh as its convex hull, so build a concave object from several geoms.
- assets/: every mesh and texture scene.xml references, by relative path. Generate meshes yourself (OBJ or STL), in Python, Blender or any other tool.
- objects.json: {"objects": [{"id": "moved", "label": "<its name>"}, {"id": "target", "label": "<its name>"}, {"id": "table", "label": "table"}]}; when the table is the target, list it once,
  as {"id": "target", "label": "table"}.
- README.md: which frames you used, the estimates you made and their uncertainty.

Runtime: python runs Python with MuJoCo, NumPy, SciPy, Pillow, imageio-ffmpeg, trimesh, Open3D, OpenCV, scikit-image,
PyMeshLab, manifold3d, usd-core, shapely, pandas, matplotlib and scikit-learn (pip list shows all); ffmpeg is on PATH.
MUJOCO_GL=osmesa supports headless rendering with
mujoco.Renderer. Test that the scene loads and rests, render it from ext1's and ext2's calibration, and compare with real frames.

Reconstruct what the videos show; do not replace objects with convenient templates if their shape matters. Mass and friction are
estimates. Do not use private data. Download nothing from the internet (no files, models, assets, datasets or packages),
and do not look up this demonstration, its videos or the dataset it comes from. Do not read authentication files. You may
use any tools, including web search, and the software installed here, including Blender (`blender`).

Before finishing run `python /work/tools/check_package.py`: it checks the format only, not quality, and prints what to fix.
Budget: 900 seconds of wall-clock time; save a valid scene well before the end. Write code and notes in English.
\end{lstlisting}
\endgroup

\section{Qualitative examples}
\label{sec:supp-qual}

\begin{figure*}[!t]
  \centering
  \includegraphics[width=\linewidth]{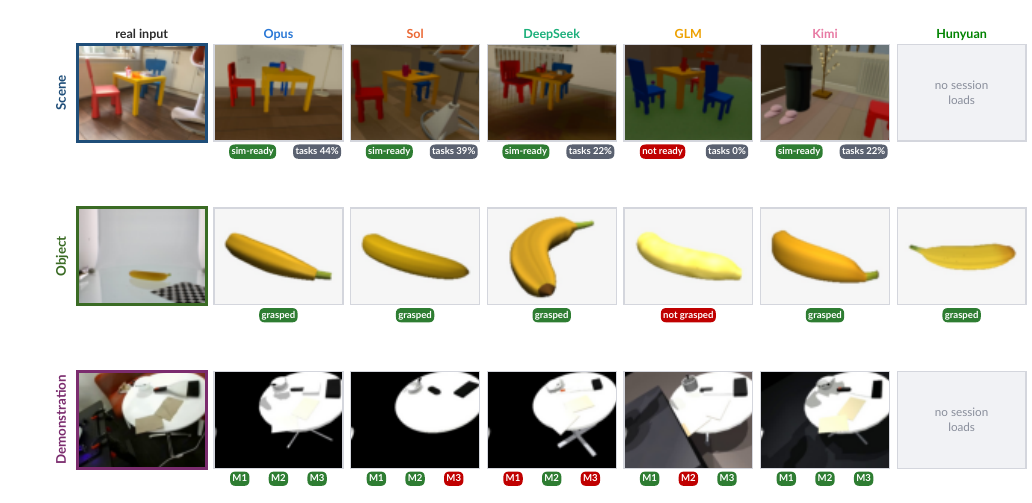}
  \caption{\textbf{Same input, six agents} (MuJoCo, public items; one session per agent). \emph{Scene}: ARKit room 42444851 at source camera 12, the evaluator's render of each submission, with its readiness and room task pass rate. \emph{Object}: YCB banana from three photos, each agent's body rendered alone, with its grasp-lift-release verdict. \emph{Demonstration}: DROID episode IRIS 2023-05-12, the simulated tabletop at a quarter of the episode, with the three replay checks.}
  \label{fig:qual_agents}
\end{figure*}

\begin{figure*}[!t]
  \centering
  \includegraphics[width=\linewidth]{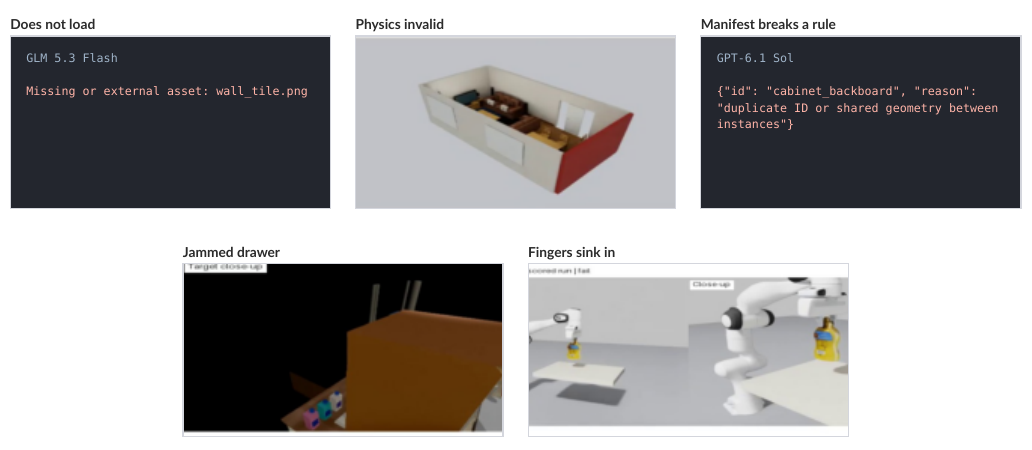}
  \caption{\textbf{Failures in the order of the funnel}, one real run each. \emph{Does not load}: the scene references a texture it never wrote. \emph{Physics invalid}: a room that fails the passive rollout. \emph{Manifest breaks a rule}: two object instances share one body. \emph{Jammed drawer}: the robot holds the handle and pulls, and the drawer moves less than 2\% of its range. \emph{Fingers sink in}: the collision body is thinner than the visible bottle.}
  \label{fig:qual_failures}
\end{figure*}

Sessions in \cref{fig:qual_agents} are selected in descending priority. For rooms we rank readiness, room task pass rate and loadability. For objects we rank grasp success, readiness and loadability. For demonstrations we rank replay pass, number of M1--M3 checks passed and whether a replay was scored. An exact tie keeps the first indexed session. \Cref{fig:qual_agents} puts the six agents side by side on one input per track, and \cref{fig:qual_failures} illustrates five room and object failures discussed in \cref{sec:robot}. The rooms show how similar the agents' appearance is and how different their verdicts are; the bananas show five graspable reconstructions that differ visibly in shape and size.

\section{Reproducibility}
\label{sec:supp-repro}

\noindent\textbf{Agents and launchers.} Session metadata identify the launcher and build for each run. Claude Opus~5.5 used Claude Code; GPT-6.1 Sol and private-only GPT-6 Astra used Codex CLI.

\noindent\textbf{Sandbox and engines.} Sessions run in containers with all capabilities dropped. MuJoCo 4.0.0 sessions get 4 CPUs and \SI{12}{GB}, Isaac Sim 6.2 sessions one GPU, 12 CPUs and \SI{48}{GB}. The Isaac generation hosts used NVIDIA RTX PRO 6000 Blackwell Server Edition GPUs. The runner assigned one device per session; the 48\,GB figure is the container memory limit. The evaluator runs in separate containers with the same engine versions and never executes agent code.

\section{Budget variation and bootstrap intervals}
\label{sec:supp-robust}

\begin{table*}[!t]
  \centering
  \footnotesize
  \begin{tabular}{@{}lcccccc@{}}
    \toprule
     & \multicolumn{3}{c}{MuJoCo} & \multicolumn{3}{c}{Isaac Sim} \\
    \cmidrule(lr){2-4}\cmidrule(l){5-7}
    Agent & room tasks & grasp & replay & room tasks & grasp & replay \\
    \midrule
    Claude Opus 5.5 & 14\,{\scriptsize[12,17]} & 70\,{\scriptsize[54,86]} & 4\,{\scriptsize[2,8]} & 25\,{\scriptsize[22,27]} & 49\,{\scriptsize[32,67]} & 3\,{\scriptsize[0,6]} \\
    GPT-6.1 Sol & 13\,{\scriptsize[11,17]} & 71\,{\scriptsize[54,87]} & 6\,{\scriptsize[3,11]} & 22\,{\scriptsize[19,25]} & 51\,{\scriptsize[35,67]} & 6\,{\scriptsize[2,11]} \\
    DeepSeek V4.1 Flash & 4\,{\scriptsize[3,6]} & 65\,{\scriptsize[51,79]} & 2\,{\scriptsize[0,3]} & 10\,{\scriptsize[8,12]} & 27\,{\scriptsize[16,41]} & 1\,{\scriptsize[0,2]} \\
    GLM 5.3 Flash & 1\,{\scriptsize[0,1]} & 40\,{\scriptsize[25,54]} & 0\,{\scriptsize[0,1]} & 1\,{\scriptsize[0,2]} & 21\,{\scriptsize[11,30]} & 0\,{\scriptsize[0,0]} \\
    Kimi K3.1 Pro & 3\,{\scriptsize[2,4]} & 59\,{\scriptsize[43,75]} & 3\,{\scriptsize[2,6]} & 3\,{\scriptsize[2,4]} & 37\,{\scriptsize[19,54]} & 2\,{\scriptsize[1,4]} \\
    Hunyuan 4 & 0\,{\scriptsize[0,1]} & 17\,{\scriptsize[10,25]} & 0\,{\scriptsize[0,0]} & 1\,{\scriptsize[0,1]} & 8\,{\scriptsize[2,14]} & 0\,{\scriptsize[0,0]} \\
    \bottomrule
\end{tabular}
 
  \caption{\textbf{Primary measures with 95\% bootstrap intervals} (mean of the three sessions per item, public items; 2,000 resamples of items): room task pass rate (ARKit), grasp-lift-release (graspable YCB objects) and replay pass (DROID), in \%.}
  \label{tab:robust}
\end{table*}

For the across-budget analysis, we average the 15-, 30- and 45-minute sessions for each public item and resample items within each agent and engine (\cref{tab:robust}). The main results in \cref{tab:main} use the 45-minute session. Based on the displayed endpoints, the room-task intervals are 1--6 percentage points wide. Claude Opus~5.5 and GPT-6.1 Sol have the highest room-task means in both engines, and their intervals overlap within each engine. The grasp intervals span 12--35 points across the 21 graspable YCB objects. The estimates for the two leading grasp agents differ by only 1 point in MuJoCo and 2 points in Isaac Sim. Mean replay pass rates range from 0\% to 6\%. Within items, the mean absolute deviation of the three sessions from their item mean reaches 12 points on room tasks, reaches 25 points on grasping and is at most 5 points on replay. This deviation includes the effect of changing the time budget. For repeatability at a fixed budget, \cref{fig:run_to_run} compares repeated sessions of the same item, agent, engine and budget.

The Overall intervals in \cref{tab:main} use only 45-minute sessions. For each of 1,000 bootstrap draws, we resample items with replacement within each track and source group, retaining its original size. All agents and both engines share the draw. We recompute the category means, track scores and Overall for each draw and report the empirical 2.5th and 97.5th percentiles.

\end{document}